\documentclass{article} %
\usepackage{iclr2027_conference,times}

\usepackage{amsmath,amsfonts,bm}

\def\eqref#1{equation~\ref{#1}}

\def\1{\bm{1}}

\DeclareMathAlphabet{\mathsfit}{\encodingdefault}{\sfdefault}{m}{sl}
\SetMathAlphabet{\mathsfit}{bold}{\encodingdefault}{\sfdefault}{bx}{n}

\DeclareMathOperator*{\argmax}{arg\,max}

\usepackage{hyperref}       %
\usepackage{url}            %
\usepackage{booktabs}       %
\usepackage{subcaption} 
\usepackage{multirow}
\usepackage{makecell}
\usepackage{adjustbox}
\usepackage[font=small]{caption}
\usepackage{amsfonts}       %
\usepackage{nicefrac}       %
\usepackage{microtype}      %
\usepackage[table]{xcolor}         %
\usepackage{xcolor}
\definecolor{changeblue}{HTML}{0057B8}
\usepackage[most]{tcolorbox}
\usepackage{mathtools}
\usepackage{amsmath,amssymb,amsfonts, amsthm}
\usepackage[ruled,vlined,linesnumbered]{algorithm2e}
\usepackage{algpseudocode}
\usepackage{graphicx}
\usepackage{textcomp}
\usepackage{parskip}
\usepackage[capitalise]{cleveref}
\usepackage{enumitem}
\usepackage{wrapfig}
\usepackage{titletoc}
\allowdisplaybreaks

\newtheorem{thm}{Theorem}[section]

\newtheorem{lem}[thm]{Lemma}

\newtheorem{prop}[thm]{Proposition}

\theoremstyle{definition}

\theoremstyle{remark}

\newtcolorbox{summarybox}{
  colback=gray!5,
  colframe=gray!70!black,
  boxrule=0.8pt,
  arc=3mm,
  left=8pt,
  right=8pt,
  top=6pt,
  bottom=6pt,
  width=\linewidth
}

\title{StaVER: A Probabilistic Formulation for Stable Routing in Mixture-of-Experts}

\author{Dandan Liang \\
School of Computing and Information Sciences, \\
Rochester Institute of Technology \\
Rochester, New York \\
\texttt{dl5974@rit.edu} \\
\And
Jianing Zhang \\
School of Electrical and Computer Engineering, \\
Purdue University \\
West Lafayette, Indiana \\
\texttt{zhan4670@purdue.edu} \\
\And
Rui Li, Haibo Yang \\
School of Computing and Information Sciences, \\
Rochester Institute of Technology \\
Rochester, New York \\
\texttt{\{rxlics,hbycis\}@rit.edu} \\
}

\iclrfinalcopy %
\begin{document}

\maketitle
\vspace{-5pt}
\begin{abstract}
Mixture-of-Experts (MoE) models scale capacity efficiently by routing each token to a small subset of experts. A key challenge in MoE models is routing instability, which can reduce training efficiency and impair model performance. Through empirical studies and theoretical analysis, we identify the discontinuity of hard Top-\(k\) selection as a source of this instability: perturbations can abruptly change the selected expert set, leading to performance degradation. To address this issue, we propose StaVER, a unified Bayesian framework that formulates MoE routing as a probabilistic inference problem. StaVER models expert assignment as a latent variable and performs routing by sampling experts from its distribution. Under this probabilistic formulation, the expected expert-selection frequencies vary continuously with perturbations, smoothing the abrupt changes in expert selection induced by hard Top-\(k\) routing. To compute this intractable posterior distribution over expert assignment, we follow variational inference to derive a unified training objective. This ELBO-guided objective unifies language modeling and load balancing, thus eliminating the need for an additional heuristic auxiliary loss. Through extensive experiments on MoE models ranging from 1.8B to 6.6B parameters, we demonstrate that StaVER achieves more stable routing, more balanced expert utilization, and consistent performance gains on both upstream and downstream tasks. Across eight downstream benchmarks, StaVER improves average accuracy up to 2.6 percentage points over the strongest baseline. In the pre-training evaluation, it obtains the lowest PPL, while reducing estimated training FLOPs by approximately 18$\%$.

\end{abstract}
\vspace{-3pt}
\section{Introduction}
\vspace{-5pt}
Recent advances in large language models (LLMs) have enabled remarkable success across diverse domains~\citep{ma2026general,wei2026swe}, but their training costs grow rapidly with model scale. Mixture-of-Experts (MoE) architectures address this challenge by activating only a small subset of experts for each input token via a learnable router~\citep{guo2026advancingexpertspecializationbetter,lv2025coupling,kang2024self}. This sparse activation increases model capacity without a commensurate increase in computational overhead~\citep{liu2024deepseek,team2026qwen3,li2025minimax}, enabling efficient training of trillion-parameter language models~\citep{cai2025survey,mu_comprehensive_2025,artetxe2021efficient}.

\begin{figure}
\vspace{-5pt}
    \centering
    \includegraphics[width=0.97\linewidth]{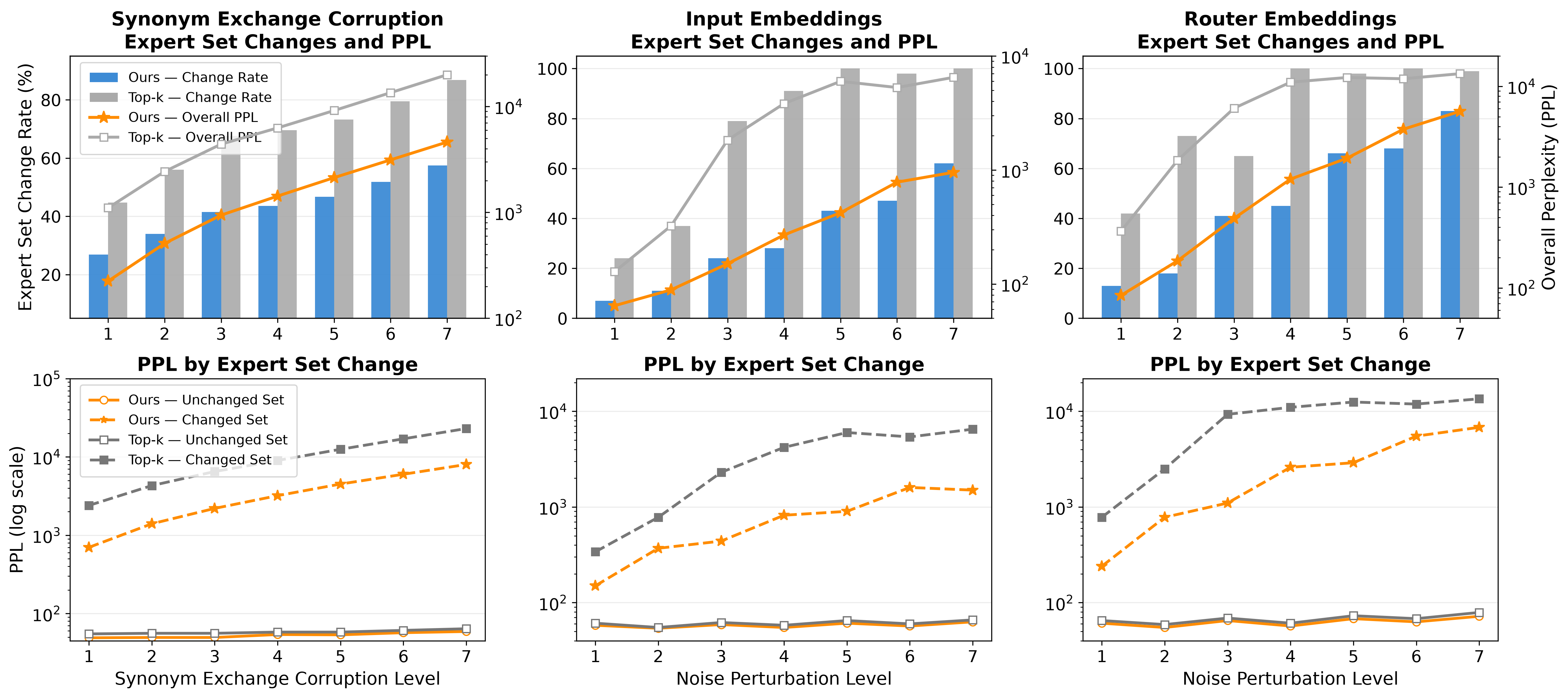}
    \vspace{-5pt}
    \caption{\textbf{Effect of routing instability.} Perturbations simulate meaning-preserving input variations at inference (\textbf{left}) and gradient-space variations affecting the router during pretraining (\textbf{middle and right}). Routing selection changes occur when a token's selected expert set differs between the unperturbed and perturbed conditions. \textbf{Top:} \texttt{StaVER} maintains lower routing change rates and lower perplexity than Top-$k$ method. \textbf{Bottom:} perplexity degradation is concentrated in tokens with changed routing.}
    \label{fig:combined_perturb}
    \vspace{-10pt}
\end{figure}

Central to MoE models is the routing mechanism~\citep{chi2022representation}. It is responsible for (i) computing routing logits that reflect token-to-expert affinity and (ii) selecting experts based on routing logits~\citep{muennighoff2409olmoe}. One of the prominent approaches is to select the $k$ highest-scoring experts, known as Top-$k$ selection~\citep{lepikhin2020gshard}. This selection enables sparse activation by mapping the routing logits to a discrete, $k$-hot expert selection mask.  However, while the logits can vary continuously with token representations or router parameters, the selection mask changes through abrupt switches between expert sets. Consequently, small changes in routing preferences can produce abrupt changes in token-to-expert assignments, making Top-$k$ routing sensitive to perturbations. Such reassignments can redirect tokens to experts insufficiently trained on similar inputs, impairing model performance. As shown in Figure~\ref{fig:combined_perturb}, perplexity increases substantially for tokens with changed expert sets  under perturbations, whereas it remains largely unchanged for those with unchanged expert sets.

This routing instability highlights a key challenge in MoE training: token-to-expert assignments can fluctuate under perturbations. Existing methods rely on training constraints to suppress routing fluctuations. StableMoE~\citep{dai_stablemoe_2022} distills the routing strategy into a separate router and freezes it in the second training stage to enforce fixed token-to-expert assignments. TGR-MoE~\citep{kada2026teacher} uses a distillation loss to guide the router toward a stable teacher. While these methods reduce routing fluctuations, their constraints on routing adaptation can interfere with task-driven router learning and optimization, potentially limiting model quality. More importantly, these methods retain the discontinuous Top-$k$ selection mechanism without directly addressing the router’s underlying sensitivity to perturbations. 
Consequently, the trained routers remain susceptible to perturbation-induced changes in expert selection at post-training and inference stages. These limitations highlight the need for an explicit mechanism that addresses the instability arising from discontinuous Top-$k$ selection, enabling stable routing while preserving sparse expert activation.

To this end, we propose \texttt{StaVER} (\underline{Sta}ble \underline{V}ariational \underline{E}xpert \underline{R}outing), a Bayesian framework for stable and efficient routing. Specifically, \texttt{StaVER} introduces a latent variable to model expert assignment, with its distribution parameterized by token-to-expert affinity scores. Routing is then performed through Monte Carlo sampling from this distribution, allowing empirical expert selection to approximate the distribution over the latent variable while achieving dynamic routing through adaptive sampling. Theoretical analysis on this routing mechanism shows that perturbations to the routing logits induce correspondingly small changes in expected expert selection frequencies, avoiding abrupt changes in the expert selection set. We adopt a variational inference scheme to approximate the intractable posterior distribution over expert assignments. The resulting objective consists of a language modeling term and a prior-matching term, allowing task-driven router optimization while encouraging balanced routing. This formulation therefore integrates routing stability and load balancing within a unified probabilistic framework, eliminating the need for a heuristic load-balancing loss. To summarize, our contribution is threefold:
\vspace{-2pt}
\begin{itemize}[leftmargin=15pt]
    \item We identify the discontinuity of Top-$k$ selection as a fundamental source of routing instability and propose a unified probabilistic formulation for the routing process. Our framework improves routing stability by addressing perturbation sensitivity, while its sampling-based routing reduces expert activations and improves overall training efficiency (Sec.~\ref{sec:routing-instability}).
    \vspace{-2pt}
    \item From this probabilistic formulation, we derive a prior-matching term that promotes balanced expert utilization. This principled objective achieves better load balancing than both heuristic auxiliary-loss methods and auxiliary-loss-free approaches (Sec.~\ref{sec:variational_routing}).
    \vspace{-2pt}
    \item In pre-training experiments across three model scales, \texttt{StaVER} (1) improves training efficiency, reducing estimated training FLOPs by approximately 18$\%$ while outperforming the strongest baseline by up to 2.6 percentage points in average accuracy; (2) maintains more stable routing than the stabilization baseline under different perturbations; and (3) achieves more balanced expert utilization than both heuristic auxiliary-loss and auxiliary-loss-free approaches (Sec.~\ref{sec:experiments}).
\end{itemize}

\vspace{-0.05in}

\section{Motivation}
\vspace{-5pt}
\label{sec:background}
\subsection{Preliminaries of MoE} 
\vspace{-2pt}
\label{sec:preliminary}
\textbf{Mixture-of-Experts routing.}
A typical MoE layer consists of $N$ experts and a router that determines which experts process
each input token~\citep{lepikhin2020gshard,fedus_switch_2022}.
Given a token representation $x$, the router assigns a normalized score for each expert,\vspace{-3pt}
\begin{equation}
    \pi_\phi(x)
    =
    \operatorname{softmax}\!\left(r_\phi(x)\right),
    \vspace{-3pt}
\end{equation}
where $r_\phi$ denotes the router logits parameterized by $\phi$, and
$\pi_{\phi,i}(x)$ is the routing score for expert $i$. 
\vspace{-3pt}

The router usually activates the $k$ $(k < N)$ experts with the highest affinity score,\vspace{-3pt}
\begin{equation}
    \mathcal{S}_k(x)
    =\operatorname{TopK}\!\left(\pi_\phi(x)\right),
    \vspace{-5pt}
\end{equation}
and computes the MoE output as\vspace{-3pt}
\begin{equation}
    {\textstyle f_{\mathrm{MoE}}(x)
    =
    \sum_{i\in\mathcal{S}_k(x)}
    \tilde{\pi}_{\phi,i}(x) E_i(x),}
    \vspace{-10pt}
\end{equation}

where $\tilde{\pi}_{\phi,i}(x)$ is the aggregation weight by renormalizing routing scores over the selected experts, and $E_i(x)$ represents the output computed by expert $i$. Thus, Top-$k$ routing makes a deterministic selection according to the ordering of its affinity scores.
\vspace{-3pt}

\textbf{Load balancing.}
To prevent expert collapse, MoE models usually augment the language modeling loss with an auxiliary load-balancing loss~\citep{shazeer2017outrageously,fedus_switch_2022}:\vspace{-2pt}
\begin{equation}
    {\textstyle \mathcal{L}
    =
    \mathcal{L}_{\mathrm{task}}
    +
    \alpha \mathcal{L}_{\mathrm{aux}},
    \qquad
    \mathcal{L}_{\mathrm{aux}}
    =
    N\sum_{i=1}^{N} f_i P_i.}\label{eq:aux_loss}
    \vspace{-5pt}
\end{equation}
Here $f_i$ denotes the fraction of routing assignments received by expert $i$, and $P_i$ is the average routing probability assigned to expert $i$. Since the actual expert load $f_i$ is determined by the discrete Top-$k$ selection, it is non-differentiable. Therefore, the auxiliary loss couples $f_i$ with the differentiable routing probability $P_i$. Minimizing this loss adjusts routing probabilities according to the actual expert load, encouraging more uniform token allocation across experts.

\vspace{-5pt}
\subsection{Instability of Hard Top-$k$ Routing}
\vspace{-3pt}
\label{sec:routing-instability}
We present how perturbations to the router gradient affect
token-to-expert assignments under hard Top-$k$ routing.
Since softmax preserves logit ordering, expert selection can be
analyzed directly in logit space.
Let $a$ and $b$ denote the experts with the $k$-th and
$(k+1)$-th largest routing logits, respectively.
We define the boundary margin as the difference between their routing logits:\vspace{-3pt}
\begin{equation}
    \Delta_k(x)
    =
    r_{\phi,a}(x)-r_{\phi,b}(x).
    \vspace{-5pt}
    \label{eq:topk-margin}
\end{equation}
This margin quantifies the change in the logit gap required to reverse the ordering of the two experts.

During training, stochastic mini-batch sampling~\citep{wu2020noisy},
contaminated examples~\citep{yang2022poisons}, nonstationary
distribution shifts~\citep{baby2025adapting}, and gradient
quantization~\citep{alistarh2017qsgd} can perturb the router gradient. These perturbations affect the router parameter update and can therefore alter the logit gap between the two boundary experts.
To examine how these changes affect expert selection, consider
a linear router $r_\phi(x)=Wx$ for a fixed token representation
$x\neq 0$.
Let $G$ denote the router gradient and $\xi$ an additive gradient
perturbation.
Starting from the same parameters $W^{(n)}$, the updates with and without gradient perturbations are given by
\vspace{-3pt}
\begin{equation}
    W^{(n+1)}
    =
    W^{(n)}-\eta G,
    \qquad
    \widehat W^{(n+1)}
    =
    W^{(n)}-\eta(G+\xi)
    =
    W^{(n+1)}-\eta\xi,
    \vspace{-5pt}
    \label{eq:gradient_perturbed_update}
\end{equation}
where $\eta>0$ is the learning rate.
We use $W^{(n+1)}$ as the reference router and evaluate $a$, $b$,
and $\Delta_k(x)$ at this update.
With the perturbed logits defined as
$\widehat{r}(x)=\widehat{W}^{(n+1)}x$,
the gap between the two boundary experts becomes\vspace{-3pt}
\begin{equation*}
    \widehat{r}_a(x)-\widehat{r}_b(x)
    =
    \Delta_k(x)
    -
    \eta\left\langle
        \xi,(e_a-e_b)x^\top
    \right\rangle_F,
    \vspace{-3pt}
\end{equation*}
where $e_i$ is the $i$-th standard basis vector and
$\langle\cdot,\cdot\rangle_F$ denotes the Frobenius inner product.
The second term is the perturbation-induced reduction in the
logit gap.
Once this reduction exceeds the original margin, the ordering
of $a$ and $b$ reverses, changing the selected expert set.
Thus, a sufficient condition for a routing change is\vspace{-3pt}
\begin{equation}
    {\textstyle\eta\left\langle
        \xi,(e_a-e_b)x^\top
    \right\rangle_F
    >
    \Delta_k(x).}
    \vspace{-8pt}
    \label{eq:routing-change-condition}
\end{equation}

When the boundary margin $\Delta_k(x)$ is small, even a small gradient perturbation can reverse the ordering of the two boundary experts and change the selected expert set. To quantify the instability of this selection, let
$\rho_{\mathrm{grad}}(x)$ denote the minimum Frobenius norm of
an additive gradient perturbation that changes the selected set.
For a positive boundary margin, every selected--unselected
expert pair has a logit gap at least $\Delta_k(x)$.
Applying the Cauchy--Schwarz inequality to these gaps, and
considering perturbations aligned with $(e_a-e_b)x^\top$, gives\vspace{-5pt}
\begin{equation}
    {\textstyle \rho_{\mathrm{grad}}(x)
    =
    \frac{\Delta_k(x)}
    {\sqrt{2}\eta\|x\|_2},}
    \label{eq:gradient-perturbation-radius}
    \vspace{-3pt}
\end{equation}
where the factor $\sqrt{2}\|x\|_2$ is the Frobenius norm of
$(e_a-e_b)x^\top$.

Eq.~\ref{eq:gradient-perturbation-radius} reveals that, for fixed \(x\) and \(\eta\), the perturbation threshold scales linearly with the boundary margin. Although routing logits vary continuously under gradient perturbations, as the boundary margin approaches zero, \textit{arbitrarily small gradient perturbations can induce small logit changes that trigger abrupt changes in expert selection.} Such discontinuity in routing change is undesirable: when related tokens are reassigned, a previously frequently selected expert may lose updates from those tokens. Meanwhile, a newly selected expert may not yet be well trained to process them. Such reassignment can therefore leave experts with insufficient training on the relevant tokens, hindering specialization and finally  degrading model performance.

\vspace{-6pt}
\section{Methodology}
\vspace{-5pt}
\label{sec:method}
Motivated by the unstable nature of hard Top-\(k\) routing, we model expert assignments probabilistically and propose a routing mechanism that approximates the marginalized output through Monte Carlo sampling. To optimize the router, we use variational inference to derive a training objective that unifies language-model fitting with expert load balancing.

\vspace{-4pt}
\subsection{Monte Carlo Stochastic Routing}
\vspace{-2pt}
\label{sec:mc-routing}

To address routing instability, we first reformulate the MoE output as a marginalization over expert assignments. Given a token $x$, let \(z\) denote its latent expert assignment. We interpret the routing scores \(\pi_\phi(x)\) over \(N\) experts as the probabilities of a categorical distribution \(q_\phi(z \mid x) = \operatorname{Cat}(\pi_\phi(x))\), which we refer to as the \textit{routing distribution}. The marginalized output is\vspace{-3pt}
\begin{equation}
    {\textstyle f_\phi(x)
    =
    \mathbb{E}_{z \sim q_\phi(z \mid x)}
    \left[E_z(x)\right]
    =
    \sum_{i=1}^{N}
    \pi_{\phi,i}(x) E_i(x),}
    \vspace{-8pt}
    \label{eq:marginalized-output}
\end{equation}

where $E_i(x)$ represents the representation computed by expert $i$. This formulation weights expert outputs directly by their routing probabilities, which vary continuously with the routing logits. A reversal in the ordering of two experts therefore changes the relative weights without abruptly including or excluding either expert from the marginalized output.

\textbf{Sparse Expert Activation.} Exact evaluation of Eq.~\ref{eq:marginalized-output} requires computing the outputs of all \(N\) experts. To retain sparse expert activation, we approximate this expectation through Monte Carlo sampling.
For each token $x$, we draw \(K\) expert indices with replacement, $z_{1:K} \overset{\mathrm{i.i.d.}}{\sim} q_\phi(z \mid x)$
and compute\vspace{-3pt}
\begin{equation}
    {\textstyle \hat{f}_K(x; z_{1:K})
    =
    \frac{1}{K}
    \sum_{j=1}^{K}
    E_{z_j}(x).}
    \vspace{-3pt}
    \label{eq:mc-marginalization}
\end{equation}
Thus, only the sampled experts need to be evaluated, with at most \(K\) distinct experts activated for each token. Repeated selections of the same expert are aggregated through their empirical frequency $n_i/K$, where
$n_i = \sum_{j=1}^{K} \mathbf{1}\{z_j=i\}$.
Since $\mathbb{E}[n_i/K] = \pi_{\phi,i}(x)$,
Eq.~\ref{eq:mc-marginalization} is an unbiased estimator of the marginalized output in Eq.~\ref{eq:marginalized-output}. \textit {We refer to this sampling-based mechanism as stochastic routing.} To relax the constraints of discrete sampling we use the Straight-Through Gumbel-Softmax trick~\citep{jang_categorical_2017}. This allows us to efficiently back-propagate the parameter gradients of the router while sampling expert candidates. Detailed discussion is provided in Appendix \ref{appen:ST_GUmbel}.

\textbf{Stable Routing.} Since each expert’s sampling frequency is an unbiased estimator of its routing probability, stochastic routing preserves the continuous dependence of expected selection frequencies on the routing logits, avoiding the discontinuity at Top-\(k\) selection boundaries identified in Sec.~\ref{sec:routing-instability}. To quantify this stability under gradient perturbations, consider the same linear router $r_\phi(x)=Wx$. Let $W$ and \(\widehat W=W-\eta\xi\) denote the parameters after the unperturbed and perturbed updates, respectively, and write \(\pi_W(x)=\mathrm{softmax}(Wx)\). We measure the perturbation-induced shift in expert selection using the total variation distance between routing distributions:\vspace{-3pt}
\begin{align}
    {\textstyle D_{\mathrm{stoch}}(x):=
    \frac{1}{2}\left\|
        \pi_{\widehat{W}}(x)
        -
        \pi_{W}(x)
    \right\|_1.}
    \label{eq:mc_change_rate}
\end{align}

\begin{prop}
\label{prop:mc_gradient_robustness}
For the stochastic router, the shift in the expert routing distribution satisfies the following bound:
\begin{equation}
    {\textstyle D_{\mathrm{stoch}}(x)
    \leq
    \frac{\eta}{2}
    \|\xi\|_F\|x\|_2.}
    \label{eq:mc_gradient_bound}
\end{equation}
Moreover, for \(x\neq 0\), \(1\leq k<N\), and any \(\epsilon>0\),
there exists a gradient perturbation satisfying Eq.~\ref{eq:gradient-perturbation-radius} that changes the Top-\(k\) selection:\vspace{-2pt}
\begin{equation}
\|\xi\|_F=\rho_{\mathrm{grad}}(x)+\epsilon.
\label{eq:boundary_aligned_perturbation}
\end{equation}
Substituting Eq.~\ref{eq:boundary_aligned_perturbation} into Eq.~\ref{eq:mc_gradient_bound} yields the following bound on the change in the stochastic routing distribution under the same perturbation:
\begin{equation}
{\textstyle D_{\mathrm{stoch}}(x)
\le
\frac{\Delta_k(x)}{2\sqrt{2}}
+\frac{\eta\epsilon}{2}\|x\|_2.}\label{eq:topk_mc_comparison}
\vspace{-8pt}
\end{equation}
\end{prop}
Proposition~\ref{prop:mc_gradient_robustness} bounds the change in the stochastic routing distribution in terms of the gradient perturbation norm. As \(\Delta_k(x)\to0\) and \(\epsilon\to0\), the perturbation in Eq.~\ref{eq:boundary_aligned_perturbation} becomes arbitrarily small while still changing the Top-\(k\) selection set. In contrast, for a fixed \(x\neq0\) and \(\eta>0\), both terms on the right-hand side of Eq.~\ref{eq:topk_mc_comparison} vanish, implying that the change in the stochastic routing distribution under the same perturbation also tends to zero. 
The proof is provided in Appendix~\ref{app:stochastic-routing-stability}.

\begin{summarybox}\vspace{-3pt}
    \textbf{Summary.} Our stochastic router learns a probabilistic selection strategy that aligns empirical expert selection with the routing distribution over the latent variable. While Top-\(k\) routing commits to the best-ranked expert set for each input, our probabilistic strategy allows routing preferences to change continuously with perturbations on router, even when the expert rankings change. Expert selection therefore follows these continuously varying preferences, smoothing the abrupt routing changes caused by switching between competing Top-\(k\) sets.
    \vspace{-5pt}
\end{summarybox}

\vspace{-2pt}
\subsection{Variational Bayesian Inference for Expert Selection}
\vspace{-2pt}
\label{sec:variational_routing}

We then consider how to learn the routing distribution from training data. For each training pair \((x,y)\), the prediction target \(y\) provides evidence for inferring the latent variable given input \(x\). Learning the routing distribution can thus be viewed as posterior inference for expert assignments given the observed training pairs. We therefore use Bayesian inference to learn the routing distribution.
Specifically, for sampled assignments \(z_{1:K}\), let $\hat{f}_K(x;z_{1:K})$ denote the corresponding MoE representation. The likelihood is defined as\vspace{-3pt}
\begin{equation}
    p_\theta(y\mid x,z_{1:K})
    =
    p_\theta
    \left(
        y
        \mid
        \hat{f}_K(x;z_{1:K})
    \right).
    \vspace{-3pt}
    \label{eq:sample_likelihood}
\end{equation}
A factorized prior \(p(z_{1:K})=\prod_{j=1}^{K}p(z_j)\) is placed over expert assignments. By Bayes' rule, the posterior is\vspace{-3pt}
\begin{equation}
    {p_\theta(z_{1:K}\mid x,y)
    =
    \frac{
        p_\theta(y\mid x,z_{1:K})p(z_{1:K})
    }{
        p_\theta(y\mid x)
    }.}
    \vspace{-3pt}
    \label{eq:routing_posterior}
\end{equation}
This posterior characterizes the distribution over expert assignments conditioned on the observed token and its prediction target. However, exact computation for the posterior is generally intractable, as evaluating $p_\theta(y \mid x)$ requires marginalizing over all possible expert assignments. We therefore propose a variational distribution \(q_\phi(z_{1:K}\mid x)\) as an approximation for the posterior in amortized variational inference~\citep{margossian2024amortized}:\vspace{-3pt}
\begin{equation}
    {\textstyle q_\phi(z_{1:K}\mid x)
    =
    \prod_{j=1}^{K} q_\phi(z_j\mid x),
    \quad
    \mathrm{where} \ q_\phi(z_j\mid x)
    =
    \operatorname{Cat}\!\left(z_j;\pi_\phi(x)\right).}
    \vspace{-5pt}
    \label{eq:joint_variational}
\end{equation}
For each training pair \((x,y)\), we seek a variational distribution \(q_\phi(z_{1:K}| x)\) that approximates the corresponding posterior \(p_\theta(z_{1:K}| x,y)\) by minimizing the Kullback-Leibler (KL) divergence with respect to variational parameter $\phi$:\vspace{-3pt}
\begin{equation}
\min_\phi \quad\mathbb{E}_{x,y}\mathrm{KL}\big(q_\phi(z_{1:K}\mid x) \| p(z_{1:K}\mid x, y)\big),\label{eq:var_obj}
\vspace{-5pt}
\end{equation}
Equivalently, we can optimize an evidence lower bound (ELBO)~\citep{kingma2014autoencoding} instead, yielding the following tractable objective.
\begin{prop}[Variational objective]
\label{prop:obj}
    Let \(\bar q_\phi(z)=\frac{1}{M}\sum_{m=1}^{M}q_\phi(z\mid x_m)\) denote the aggregated routing distribution. We derive the following training objective from the ELBO associated with Eq.~\ref{eq:var_obj} for \(K\geq1\): \vspace{-7pt}
\begin{equation}
\mathcal L_{\mathrm{train}}
=
-\underbrace{\textstyle\frac{1}{M}\sum_{m=1}^{M}
\mathbb E_{z_{1:K}\sim q_\phi(\cdot\mid x_m)}
\log p_\theta\left(y_m\mid\hat f_K(x_m;z_{1:K})\right)}_{\mathcal{L}_{\mathrm{LM}}}
+ 
\alpha\underbrace{D_{\mathrm{KL}}\left(\bar q_\phi(z)\|p(z)\right)}_{\mathcal{L}_{\mathrm{prior}}}.\label{eq:thm}
\vspace{-13pt}
\end{equation}
\end{prop}
Here, $z_{1:K}$ denotes $K$ i.i.d. samples from $q_\phi(z\mid x)$, $\hat{f}_K(x;z_{1:K})
    =\frac{1}{K}
    \sum_{j=1}^K
    E_{z_j}(x)$ is the MoE output, and $\alpha$ is a scaling parameter for the regularization magnitude. The proof is in Appendix~\ref{app:variational-objective}.

\textbf{LLM fitting.} The first term  $\mathcal{L}_{\mathrm{LM}}$ corresponds to the language modeling loss under stochastic expert routing. For each sampled configuration \(z_{1:K}\), the model computes its prediction from \(\hat f_K(x;z_{1:K})\) and evaluates the standard NLL loss. Taking the expectation over sampled expert assignments therefore preserves the original language modeling objective, i.e., training the router to favor expert assignments with better predictions.

\textbf{Prior matching.} The second term $\mathcal{L}_{\mathrm{prior}}$ regularizes the average routing probability assigned to each expert across the batch toward a prior $p(z)$. Importantly, the prior is imposed on the routing of the batch of tokens across experts, individual tokens remain free to select the most suited experts.

Since the prior-matching term minimizes the discrepancy between the routing distribution and the prior, the prior provides a natural way to guide the routing distribution. To encourage balanced expert utilization, we adopt a \textit{uniform prior} over experts,
$
    p(z=i)
    =
    \frac{1}{N},
    i=1,\ldots,N.
$ Then, the prior-matching term becomes
\vspace{-8pt}
\begin{equation}
{\textstyle D_{\mathrm{KL}}
\left(
\bar{q}_{\phi}(z)
\;\|\;
p(z)
\right)
=
\sum_{n=1}^{N}
\bar{\pi}_{\phi,n}
\log
\frac{\bar{\pi}_{\phi,n}}{1/N}.}
\vspace{-5pt}
\label{eq:kl_balance}
\end{equation}
\textbf{Uniform Prior as Load Balancing.} Here, Eq.~\ref{eq:kl_balance} is minimized when
$\bar{\pi}_{\phi,i}=1/N$. Therefore, minimizing this term  encourages a uniform expert distribution, resulting in more balanced expert utilization. Compared with the auxiliary load balancing loss Eq.~\ref{eq:aux_loss} introduced in conventional MoEs, this term achieves load balancing by matching the routing distribution to a uniform prior.

\begin{summarybox}\vspace{-3pt}
    \textbf{Summary.} Proposition~\ref{prop:obj} shows that language-model fitting and load balancing follow from a single variational objective. Conventional MoEs balance expert loads by adding a heuristic auxiliary loss to the language-modeling objective. This loss can produce interference gradients that conflict with language-model optimization~\citep{wang2024auxiliary,guo2026advancingexpertspecializationbetter}. Our formulation instead derives both terms from the same variational objective in a principled manner, with load balancing provided by prior matching.\vspace{-5pt}
\end{summarybox}

\vspace{-2pt}
\section{Experiments}
\vspace{-6pt}
\label{sec:experiments}

In this section, we evaluate our proposed \texttt{StaVER} by answering the following four questions:
\vspace{-2pt}
\begin{itemize}[leftmargin=15pt]
    \item \textbf{RQ1}: Does our proposed \texttt{StaVER} improve overall performance across both upstream and downstream tasks compared to Top-$k$ baselines?\vspace{-2pt}
    \item \textbf{RQ2}: Is the router of \texttt{StaVER} robust to different types of perturbations?\vspace{-2pt}
    \item \textbf{RQ3}: How does the derived prior-matching term influence expert utilization and routing entropy?\vspace{-2pt}
    \item \textbf{RQ4}: What is the impact of different design choices, including the stochastic router and $\mathcal{L}_{\mathrm{prior}}$, on model performance?
\end{itemize}
\vspace{-3pt}
\subsection{Experimental Setup} 
\vspace{-3pt}

\textbf{Datasets.} The proposed method is evaluated on a total of $8$ benchmarks, covering three major aspects of downstream tasks:
\textit{(1) Commonsense Reasoning:} PIQA~\citep{bisk2019piqareasoningphysicalcommonsense}, SIQA~\citep{sap2019socialIQa}, WinoGrande~\citep{ai2:winogrande}, and HellaSwag~\citep{zellers2019hellaswag}, 
\textit{(2) Science Question Answering:} ARC-Easy~\citep{allenai:arc};
\textit{(3) Natural Language Understanding:} MNLI~\citep{N18-1101}, QNLI~\citep{wang-etal-2018-glue}, and SST-2~\citep{socher-etal-2013-recursive}

\textbf{Baselines.} We compare our method with five representative Top-$k$ MoE pre-training methods to evaluate model performance and stability. GShard~\citep{lepikhin2020gshard} provides a conventional Top-$k$ routing baseline, while DeepSeekMoE~\citep{dai2024deepseekmoe} incorporates shared experts that continuously learn common knowledge from all tokens. Switch Transformer~\citep{fedus_switch_2022} selectively uses higher precision in the router to improve stability. StableMoE~\citep{dai_stablemoe_2022}  stabilizes the router with a two stage training. We also include Auxiliary-FreeMoE~\citep{wang2024auxiliary} as a load-balancing baseline, which balances expert load by adding biases to routing logits.

\textbf{Setup.} All models are pretrained from scratch on 30B tokens from FineWeb-Edu~\citep{penedo2024finewebdatasetsdecantingweb}. We consider three model sizes, ranging from 1.8B to 6.6B parameters. The models comprise 24 Transformer layers with a hidden size of 1,024 and 16 attention heads. Each MoE layer has an intermediate size of 4,096 per expert. For each token, Top-\(k\) baselines activate \(K\) experts, while our method draws \(K\) samples, with \(K = \{2, 4, 8\}\) for the different model sizes. Detailed in Appendix~\ref{app:exp_detail}.

\definecolor{headerblue}{RGB}{218,221,225}
\definecolor{stripeblue}{RGB}{241,242,244}
\definecolor{upred}{RGB}{220,80,80}
\definecolor{downblue}{RGB}{75,120,165}
\definecolor{samegray}{RGB}{120,120,120}

\newcommand{\best}[1]{\textbf{#1}}
\newcommand{\second}[1]{\underline{#1}}

\newcommand{\up}[1]{%
  \raisebox{0.45ex}{\scriptsize\textcolor{upred}{\(\uparrow\)#1}}}
\newcommand{\down}[1]{%
  \raisebox{0.45ex}{\scriptsize\textcolor{downblue}{\(\downarrow\)#1}}}
\newcommand{\same}[1]{%
  \raisebox{0.45ex}{\scriptsize\textcolor{samegray}{\(\rightarrow\)#1}}}

\newcommand{\base}[1]{%
  \makebox[2.25em][r]{#1}%
  \makebox[2.45em][l]{}}

\newcommand{\change}[2]{%
  \makebox[2.25em][r]{#1}%
  \makebox[2.45em][l]{#2}}

\begin{table}[t]
\centering
\small
\setlength{\tabcolsep}{2.5pt}
\renewcommand{\arraystretch}{1.18}

\caption{\textbf{Performance on different downstream tasks.}
We provide accuracy across eight downstream benchmarks for different
MoE routing methods and model scales. Bold values denote the best
performance, underlined values denote the second-best performance,
and arrows show the difference relative to GShard.}
\label{tb:downstream_main}
\vspace{-7pt}
\begin{adjustbox}{max width=\textwidth}
\begin{tabular}{l|l|cccccccc|c}
\toprule

\rowcolor{headerblue}
\textbf{Setting}
& \textbf{Method}
& \textbf{ARC-E}
& \textbf{PIQA}
& \textbf{SIQA}
& \textbf{WINO}
& \textbf{HELLA}
& \textbf{MNLI}
& \textbf{QNLI}
& \textbf{SST-2}
& \textbf{Avg.} \\

\midrule

& GShard
& \base{41.4}
& \base{59.1}
& \base{\second{39.0}}
& \base{50.1}
& \base{32.0}
& \base{34.0}
& \base{49.7}
& \base{55.3}
& \base{45.1} \\

\rowcolor{stripeblue}
\cellcolor{white}
& Switch Transformer
& \change{38.8}{\down{2.6}}
& \change{\second{60.6}}{\up{1.5}}
& \change{38.0}{\down{1.0}}
& \change{\second{50.7}}{\up{0.6}}
& \change{32.2}{\up{0.2}}
& \change{34.6}{\up{0.6}}
& \change{47.5}{\down{2.2}}
& \change{59.3}{\up{4.0}}
& \change{45.2}{\up{0.1}} \\

& StableMoE
& \change{\second{41.6}}{\up{0.2}}
& \change{59.6}{\up{0.5}}
& \change{38.7}{\down{0.3}}
& \change{50.6}{\up{0.5}}
& \change{\second{32.7}}{\up{0.7}}
& \change{\second{34.9}}{\up{0.9}}
& \change{\second{51.5}}{\up{1.8}}
& \change{51.0}{\down{4.3}}
& \change{45.1}{\same{0.0}} \\

\rowcolor{stripeblue}
\cellcolor{white}
& Auxiliary-FreeMoE
& \change{41.5}{\up{0.1}}
& \change{59.7}{\up{0.6}}
& \change{38.8}{\down{0.2}}
& \change{50.5}{\up{0.4}}
& \change{32.6}{\up{0.6}}
& \change{34.8}{\up{0.8}}
& \change{51.3}{\up{1.6}}
& \change{52.0}{\down{3.3}}
& \change{45.2}{\up{0.1}} \\

& DeepSeekMoE
& \change{40.9}{\down{0.5}}
& \change{59.5}{\up{0.4}}
& \change{\second{39.0}}{\same{0.0}}
& \change{49.0}{\down{1.1}}
& \change{32.6}{\up{0.6}}
& \change{33.1}{\down{0.9}}
& \change{47.4}{\down{2.3}}
& \change{\second{60.9}}{\up{5.6}}
& \change{\second{45.3}}{\up{0.2}} \\

\rowcolor{stripeblue}
\cellcolor{white}
\multirow{-6}{*}{%
  \makecell[l]{\textbf{8 Experts}\\\textit{1.8B params}}}
& \textbf{Ours}
& \change{\best{44.4}}{\up{3.0}}
& \change{\best{61.3}}{\up{2.2}}
& \change{\best{39.2}}{\up{0.2}}
& \change{\best{51.2}}{\up{1.1}}
& \change{\best{33.2}}{\up{1.2}}
& \change{\best{35.7}}{\up{1.7}}
& \change{\best{52.4}}{\up{2.7}}
& \change{\best{64.0}}{\up{8.7}}
& \change{\best{47.7}}{\up{2.6}} \\

\midrule
& GShard
& \base{43.0}
& \base{60.5}
& \base{38.8}
& \base{50.2}
& \base{32.9}
& \base{35.5}
& \base{52.5}
& \base{\second{64.8}}
& \base{47.3} \\

\rowcolor{stripeblue}
\cellcolor{white}
& Switch Transformer
& \change{41.5}{\down{1.5}}
& \change{60.7}{\up{0.2}}
& \change{\second{39.4}}{\up{0.6}}
& \change{50.4}{\up{0.2}}
& \change{32.1}{\down{0.8}}
& \change{\second{36.5}}{\up{1.0}}
& \change{52.9}{\up{0.4}}
& \change{64.0}{\down{0.8}}
& \change{47.2}{\down{0.1}} \\

& StableMoE
& \change{42.9}{\down{0.1}}
& \change{60.8}{\up{0.3}}
& \change{38.9}{\up{0.1}}
& \change{50.3}{\up{0.1}}
& \change{33.0}{\up{0.1}}
& \change{35.8}{\up{0.3}}
& \change{52.8}{\up{0.3}}
& \change{61.7}{\down{3.1}}
& \change{47.0}{\down{0.3}} \\

\rowcolor{stripeblue}
\cellcolor{white}
& Auxiliary-FreeMoE
& \change{42.8}{\down{0.2}}
& \change{60.9}{\up{0.4}}
& \change{39.0}{\up{0.2}}
& \change{50.2}{\same{0.0}}
& \change{33.1}{\up{0.2}}
& \change{35.9}{\up{0.4}}
& \change{52.7}{\up{0.2}}
& \change{62.0}{\down{2.8}}
& \change{47.1}{\down{0.2}} \\

& DeepSeekMoE
& \change{\second{43.2}}{\up{0.2}}
& \change{\second{61.4}}{\up{0.9}}
& \change{39.2}{\up{0.4}}
& \change{\second{50.5}}{\up{0.3}}
& \change{\second{33.3}}{\up{0.4}}
& \change{36.2}{\up{0.7}}
& \change{\second{53.3}}{\up{0.8}}
& \change{64.2}{\down{0.6}}
& \change{\second{47.7}}{\up{0.4}} \\

\rowcolor{stripeblue}
\cellcolor{white}
\multirow{-6}{*}{%
  \makecell[l]{\textbf{16 Experts}\\\textit{3.4B params}}}
& \textbf{Ours}
& \change{\best{47.2}}{\up{4.2}}
& \change{\best{63.9}}{\up{3.4}}
& \change{\best{40.7}}{\up{1.9}}
& \change{\best{52.8}}{\up{2.6}}
& \change{\best{35.6}}{\up{2.7}}
& \change{\best{38.3}}{\up{2.8}}
& \change{\best{55.4}}{\up{2.9}}
& \change{\best{68.6}}{\up{3.8}}
& \change{\best{50.3}}{\up{3.0}} \\
\midrule

& GShard
& \base{\second{47.2}}
& \base{64.5}
& \base{\second{41.7}}
& \base{53.2}
& \base{\second{36.9}}
& \base{38.9}
& \base{56.2}
& \base{\second{70.8}}
& \base{\second{51.2}} \\

\rowcolor{stripeblue}
\cellcolor{white}
& Switch Transformer
& \change{46.1}{\down{1.1}}
& \change{\second{64.8}}{\up{0.3}}
& \change{41.1}{\down{0.6}}
& \change{\second{53.6}}{\up{0.4}}
& \change{36.6}{\down{0.3}}
& \change{\second{39.2}}{\up{0.3}}
& \change{55.8}{\down{0.4}}
& \change{70.2}{\down{0.6}}
& \change{50.9}{\down{0.3}} \\

& StableMoE
& \change{45.6}{\down{1.6}}
& \change{63.5}{\down{1.0}}
& \change{40.8}{\down{0.9}}
& \change{52.9}{\down{0.3}}
& \change{36.1}{\down{0.8}}
& \change{38.5}{\down{0.4}}
& \change{56.0}{\down{0.2}}
& \change{66.7}{\down{4.1}}
& \change{50.0}{\down{1.2}} \\

\rowcolor{stripeblue}
\cellcolor{white}
& Auxiliary-FreeMoE
& \change{45.8}{\down{1.4}}
& \change{63.7}{\down{0.8}}
& \change{40.9}{\down{0.8}}
& \change{52.8}{\down{0.4}}
& \change{36.2}{\down{0.7}}
& \change{38.6}{\down{0.3}}
& \change{56.1}{\down{0.1}}
& \change{67.0}{\down{3.8}}
& \change{50.1}{\down{1.1}} \\

& DeepSeekMoE
& \change{46.8}{\down{0.4}}
& \change{64.2}{\down{0.3}}
& \change{41.5}{\down{0.2}}
& \change{53.0}{\down{0.2}}
& \change{36.4}{\down{0.5}}
& \change{38.8}{\down{0.1}}
& \change{\second{56.5}}{\up{0.3}}
& \change{68.6}{\down{2.2}}
& \change{50.7}{\down{0.5}} \\

\rowcolor{stripeblue}
\cellcolor{white}
\multirow{-6}{*}{%
  \makecell[l]{\textbf{32 Experts}\\\textit{6.6B params}}}
& \textbf{Ours}
& \change{\best{50.1}}{\up{2.9}}
& \change{\best{66.7}}{\up{2.2}}
& \change{\best{42.3}}{\up{0.6}}
& \change{\best{54.5}}{\up{1.3}}
& \change{\best{38.1}}{\up{1.2}}
& \change{\best{41.0}}{\up{2.1}}
& \change{\best{58.6}}{\up{2.4}}
& \change{\best{73.4}}{\up{2.6}}
& \change{\best{53.1}}{\up{1.9}} \\
\bottomrule
\end{tabular}
\end{adjustbox}
\vspace{-5pt}
\end{table}
\vspace{-3pt}
\subsection{Overall Performance (RQ1)} 
\vspace{-3pt}
To demonstrate the effectiveness of stable routing in enhancing model performance, we evaluate our method on both upstream and downstream tasks. For downstream tasks, we compare our method with all baselines across eight benchmarks. For upstream evaluation, we compare PPL, NLL loss and computation FLOPs to assess training efficiency.

\noindent\textbf{Finding 1. \texttt{StaVER} consistently improves downstream task performance.} As shown in Table~\ref{tb:downstream_main}, \texttt{StaVER} achieves the highest accuracy on all eight downstream benchmarks, and its advantage over the baselines persists as model size increases. The 1.8B \texttt{StaVER} model reaches an average accuracy of 47.7$\%$, matching the strongest 3.4B baseline with roughly half the total parameters. These results support the effectiveness of enhancing routing stability in improving downstream performance across model sizes. More results for models pretrained on another dataset are provided in Appendix~\ref{app:dolma}.

\noindent\textbf{Finding 2. \texttt{StaVER} achieves better training efficiency.} In Table~\ref{tab:pretraining_main}, we provide the model performance and computational costs of different MoE baselines. \texttt{StaVER} achieves the lowest training and test perplexity among all compared methods. For Switch Transformer and StableMoE, we retain their original Top-1 routing designs, accounting for their lower FLOPs. Compared with other Top-$k$ baselines, our sampling-based routing enables \texttt{StaVER} to activate fewer unique experts, reducing estimated training and inference FLOPs by approximately 18$\%$. With this reduced computation, \texttt{StaVER} lowers test perplexity from 26.79 to 25.98 relative to the strongest baseline in model performance. More evidence of \texttt{StaVER}’s training efficiency, including NLL loss curves, and different model scale, is provided in the Appendix~\ref{app:add_exp}.

\begin{table*}[t]
\centering
\small

\definecolor{PretrainOurs}{HTML}{EAF2FB}

\caption{\textbf{Upstream task evaluation.}
Comparison of total and active parameter counts, estimated training and inference costs, and perplexity on the training and test sets. W-Clock measures the wall-clock time for the training process in GPU hour.}
\label{tab:pretraining_main}

\vspace{-7pt}
\setlength{\tabcolsep}{0pt}
\renewcommand{\arraystretch}{1.18}

\begin{tabular}{
@{}
>{\raggedright\arraybackslash}p{0.18\linewidth}
>{\centering\arraybackslash}p{0.08\linewidth}
>{\centering\arraybackslash}p{0.08\linewidth}
>{\centering\arraybackslash}p{0.15\linewidth}
>{\centering\arraybackslash}p{0.12\linewidth}
>{\centering\arraybackslash}p{0.17\linewidth}
>{\centering\arraybackslash}p{0.11\linewidth}
>{\centering\arraybackslash}p{0.11\linewidth}
@{}
}
\toprule
\raisebox{-2.05ex}[0pt][0pt]{Method}
& \multicolumn{2}{c}{Parameters (B)}
& \multicolumn{2}{c}{Training cost}
& \multicolumn{1}{c}{Inference cost}
& \multicolumn{2}{c}{Language modeling} \\
\cmidrule(lr){2-3}
\cmidrule(lr){4-5}
\cmidrule(lr){6-6}
\cmidrule(l){7-8}
& Total
& Active
& FLOPs $\downarrow$
& W-Clock$\downarrow$
& FLOPs/token $\downarrow$
& Train PPL $\downarrow$
& Test PPL $\downarrow$ \\
\midrule
GShard
& 1.8 & 0.56 & 9.57$\times 10^{19}$ & 92.9h
& 1.31$\times 10^{9}$ & 26.52 & 26.79 \\
Switch Transformer
& 1.8 & 0.36 & 6.62$\times 10^{19}$ & 83.3h
& 9.10$\times 10^{8}$ & 27.44 & 27.69 \\
StableMoE
& 1.8 & 0.36 & 6.62$\times 10^{19}$ & 88.4h
& 9.10$\times 10^{8}$ & 31.00 & 30.27 \\
DeepSeekMoE
& 1.8 & 0.56 & 9.57$\times 10^{19}$ & 91.7h
& 1.31$\times 10^{9}$ & 28.10 & 28.47 \\
Auxiliary-FreeMoE
& 1.8 & 0.56 & 9.57$\times 10^{19}$ & 90.7h
& 1.31$\times 10^{9}$ & 30.51 & 30.75 \\
\rowcolor{PretrainOurs}
\textbf{Ours}
& 1.8 & 0.44 & 7.80$\times 10^{19}$ & 84.0h
& 1.07$\times 10^{9}$ & \textbf{25.74} & \textbf{25.98} \\
\bottomrule
\end{tabular}
\vspace{-10pt}
\end{table*}
\vspace{-5pt}
\subsection{Routing Stability (RQ2)}
\vspace{-3pt}
To examine whether \texttt{StaVER}’s router remains stable under perturbations, we consider three perturbation types: synonym substitution~\citep{wang2023large,singh2024robustness}, input embedding perturbations~\citep{zoph2022st}, and router embedding perturbations~\citep{agarwal2022estimating, wu2022indistributioncompatibilityoutofdistributiondetection}. These settings simulate variations that the router may encounter during pretraining and downstream stages. Performance under different perturbation levels is evaluated using perplexity for pretraining and accuracy for downstream tasks. Detailed settings are provided in Appendix~\ref{app:pertub}.

\begin{figure*}[t]
    \centering
    \begin{minipage}[t]{0.48\textwidth}
        \vspace{0pt}
        \centering
        \includegraphics[width=\linewidth]{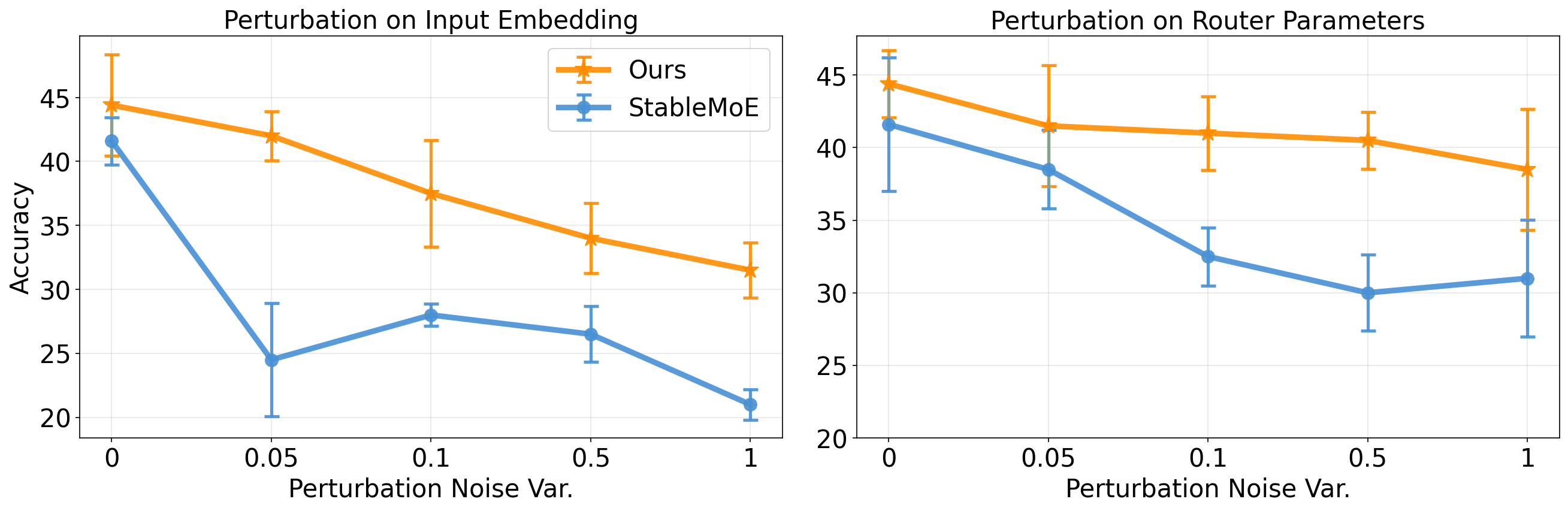}
        \vspace{-15pt}
        \caption{%
            \textbf{Robustness under perturbations.}
            This figure compares accuracy drop under input-embedding
            perturbations and router-parameter perturbations.
            \texttt{StaVER} shows smaller performance drops and lower
            variance than StableMoE across perturbation levels.
        }
        \label{fig:perturbation}
    \end{minipage}
    \hfill
    \begin{minipage}[t]{0.48\textwidth}
        \vspace{0pt}
        \centering
        \includegraphics[width=\linewidth]{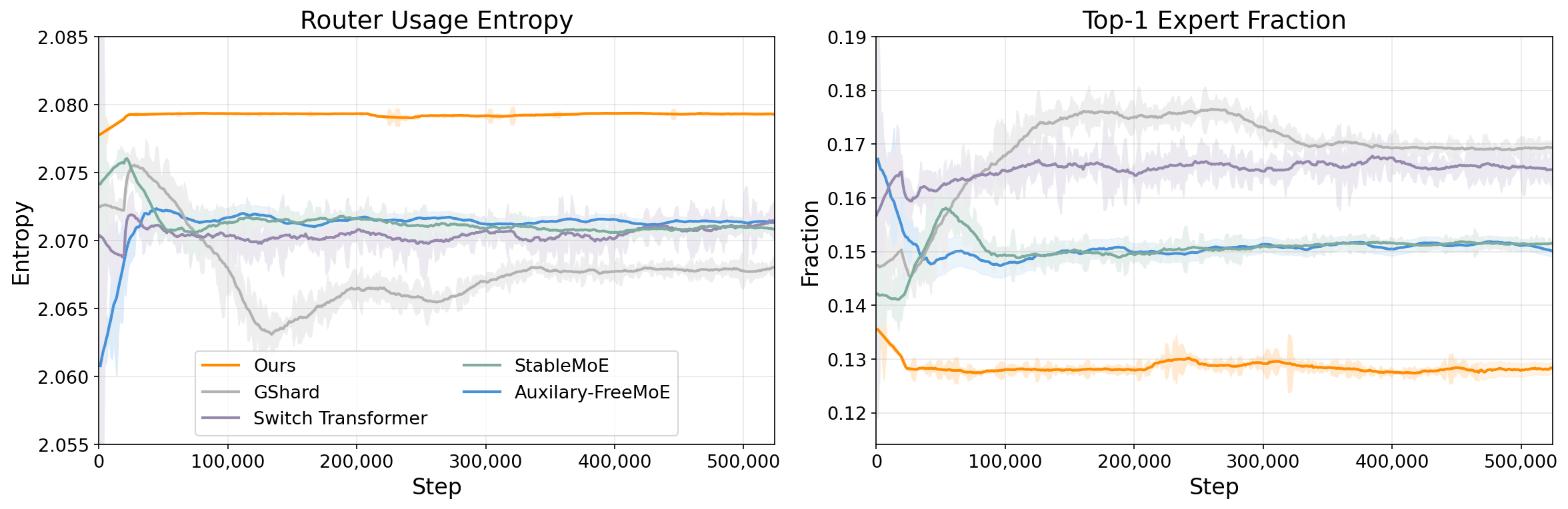}
        \vspace{-15pt}
        \caption{%
            \textbf{Load balancing behavior during pretraining.}
            We compare RUE and Top-$1$ EF across our method and
            various baselines. Higher RUE indicates more balanced
            expert activation, while a lower Top-$1$ EF suggests
            less load concentration.
        }
        \label{fig:router_comparison}
    \end{minipage}
    \vspace{-5pt}
\end{figure*}
\noindent\textbf{Finding 3. \texttt{StaVER} maintains more stable routing on the upstream task.} In Figure~\ref{fig:combined_perturb}, \texttt{StaVER} consistently exhibits lower routing change rates and lower overall perplexity than Top-$k$ routing across all three perturbation types. The lower panels show that both methods retain similarly low perplexity on tokens with unchanged routing. In contrast, tokens with changed routing exhibit much higher perplexity, with the gap exceeding an order of magnitude under stronger perturbations. \textit{The pronounced perplexity degradation is concentrated among tokens whose routing changes.} \texttt{StaVER} reduces the proportion of these tokens and achieves lower perplexity within this group, jointly limiting the degradation in overall language modeling performance.

\noindent\textbf{Finding 4. \texttt{StaVER} reduces downstream performance degradation under perturbations.} To further validate the stability of the proposed method, we compare it with StableMoE under perturbations. Figure~\ref{fig:perturbation} shows that \texttt{StaVER} maintains higher accuracy and exhibits smaller overall accuracy drops under both perturbation types. The accuracy gap between the two methods is larger under perturbations than without perturbations, indicating that \texttt{StaVER}’s advantage extends beyond its higher initial accuracy to greater robustness. These results further support the effectiveness of the proposed stochastic router in improving robustness to perturbations.

\vspace{-3pt}
\subsection{Prior Matching Loss (RQ3)}
\vspace{-3pt}
\label{exp:load_balancing}

To verify that the prior matching term $\mathcal{L}_{\mathrm{prior}}$ in our unified variational objective promotes load balancing, we analyze expert utilization from two perspectives. We first track Routing Usage Entropy (RUE) and Top-1 Expert Fraction (Top-1 EF) during pretraining. We then examine expert load distributions on SST-2, measured by the percentage of tokens processed by each expert. Detailed metric definitions are provided in Appendix~\ref{app:evauation metrics}.

\noindent\textbf{Finding 5. $\mathcal{L}_{\mathrm{prior}}$ improves overall load balance and reduces load concentration.} We compare our prior matching term with four baselines covering auxiliary-loss-based and auxiliary-free balancing. Figure~\ref{fig:router_comparison} shows that \texttt{StaVER} achieves the highest RUE throughout training, indicating more uniform expert usage in expectation. The lower Top-1 Expert Fraction further indicates reduced concentration of token assignments on the most frequently activated expert. Concentrating training tokens on a few experts leaves the others under-trained and model capacity underutilized. These improvements support more balanced allocation of training tokens across experts.

\noindent\textbf{Finding 6. $\mathcal{L}_{\mathrm{prior}}$ promotes more consistent load balancing.} We further observe that the baselines exhibit higher variance in load-balancing performance, whereas \texttt{StaVER} achieves more consistent results (Figure~\ref{fig:router_comparison}). Conventional auxiliary losses adjust routing probabilities based on observed expert load, but hard Top-$k$ selection makes actual load respond discontinuously to these adjustments. Auxiliary-Free balancing uses fixed bias updates that can amplify small load differences into larger changes in expert assignments. In contrast, $\mathcal{L}_{\mathrm{prior}}$ directly regularizes the routing distribution governing stochastic routing in \texttt{StaVER}. The resulting empirical expert usage is an unbiased estimate of the routing probabilities, allowing prior matching to regulate expected expert load directly.

\begin{figure}
    \centering
    \includegraphics[width=\linewidth]{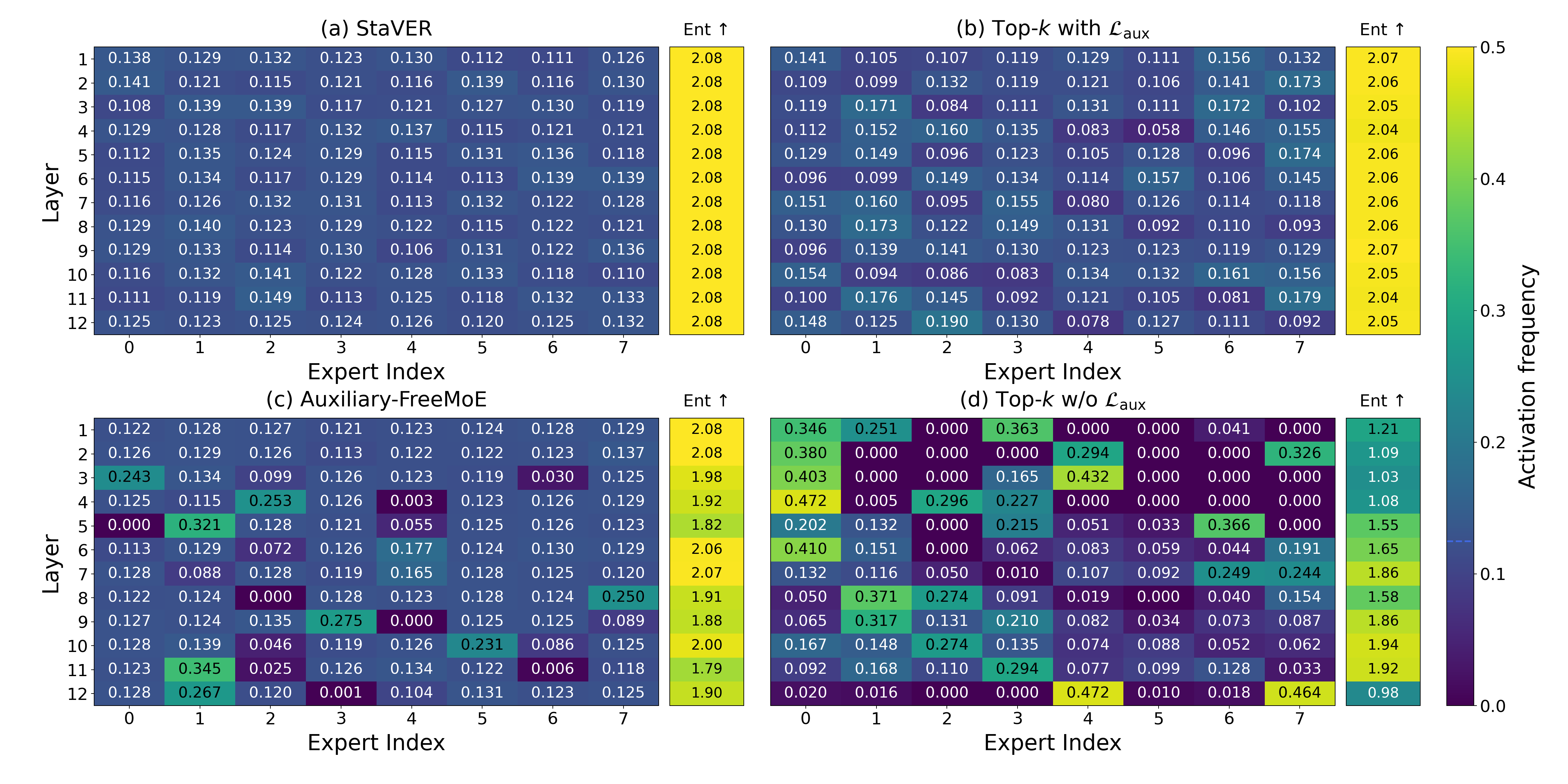}
    \vspace{-23pt}
    \caption{\textbf{Statistical analysis of expert load.} Each row reports normalized expert activation frequencies within a layer. The adjacent column gives the corresponding load entropy (Ent $\uparrow$), with higher values indicating more balanced expert utilization. \texttt{StaVER} maintains near-uniform expert usage across all layers.}
    \label{fig:heatmap}
    \vspace{-10pt}
\end{figure}

\noindent\textbf{Finding 7. $\mathcal{L}_{\mathrm{prior}}$ enables balanced expert utilization.} Figure~\ref{fig:heatmap} compares expert load distributions of the last 12 layers on SST-2. Top-$k$ without $\mathcal{L}_{\mathrm{aux}}$ concentrates activations on a few experts, leaving several others almost unused. Adding $\mathcal{L}_{\mathrm{aux}}$ substantially improves balance, yielding load entropy between 2.04 and 2.07. Auxiliary-FreeMoE achieves comparable balance in some layers but retains near-zero expert usage in others, with entropy falling to 1.79. Meanwhile, our method maintains load entropy near the maximum $\ln 8 \approx 2.08$ in all 12 examined layers. Expert activation shares remain close to $1/8$, indicating balanced utilization of all eight experts at every depth.

\definecolor{staverdivider}{HTML}{CAD1D5}
\definecolor{staverdrop}{HTML}{4C78A8}
\definecolor{staverhighlight}{RGB}{241,242,244}
\definecolor{staverrule}{HTML}{333333}

\newcommand{\staverscore}[2]{%
  #1\textsuperscript{\textcolor{staverdrop}{\(\downarrow#2\)}}%
}
\newcommand{\staverbest}[1]{%
  \textbf{#1}\phantom{\textsuperscript{\(\downarrow0.0\)}}%
}

\begin{table*}[t]
  \centering
  \caption{\textbf{Ablation of \texttt{StaVER} components.} Downstream accuracy of models trained by replacing \(R_{\mathrm{stoch}}\) with Top-\(k\) routing and \(\mathcal{L}_{\mathrm{prior}}\) with \(\mathcal{L}_{\mathrm{aux}}\), individually or jointly (“w/o all”).
  }
  \vspace{-5pt}
  \label{tab:staver-ablation}
  \begingroup
  \small
  \setlength{\tabcolsep}{5pt}
  \renewcommand{\arraystretch}{1.22}
  \arrayrulecolor{staverrule}
  \resizebox{\textwidth}{!}{%
  \begin{tabular}{l*{9}{c}}
    \toprule
    \textbf{Variant}
    & \textbf{ARC-E} & \textbf{PIQA} & \textbf{SIQA}
    & \textbf{WINO} & \textbf{HELLA} & \textbf{MNLI}
    & \textbf{QNLI} & \textbf{SST-2} & \textbf{AVG} $\uparrow$ \\
    \midrule
    \arrayrulecolor{staverdivider}
    \arrayrulecolor{staverrule}
    \rowcolor{staverhighlight}
    \textbf{StaVER (full)}
    & \staverbest{44.4} & \staverbest{61.3} & \staverbest{39.2}
    & \staverbest{51.2} & \staverbest{33.2} & \staverbest{35.7}
    & \staverbest{52.4} & \staverbest{64.0} & \staverbest{47.7} \\
    w/o $R_{\mathrm{stoch}}$
    & \staverscore{42.4}{2.0} & \staverscore{59.4}{1.9}
    & \staverscore{38.4}{0.8} & \staverscore{49.9}{1.3}
    & \staverscore{32.6}{0.6} & \staverscore{34.8}{0.9}
    & \staverscore{47.7}{4.7} & \staverscore{57.3}{6.7}
    & \staverscore{45.3}{2.4} \\
    w/o $\mathcal{L}_{\mathrm{prior}}$
    & \staverscore{40.5}{3.9} & \staverscore{60.7}{0.6}
    & \staverscore{38.0}{1.2} & \staverscore{50.7}{0.5}
    & \staverscore{32.7}{0.5} & \staverscore{35.0}{0.7}
    & \staverscore{48.5}{3.9} & \staverscore{60.4}{3.6}
    & \staverscore{45.8}{1.9} \\
    \arrayrulecolor{staverdivider}
    \arrayrulecolor{staverrule}
     w/o all
    & \staverscore{38.8}{5.6} & \staverscore{60.6}{0.7}
    & \staverscore{38.0}{1.2} & \staverscore{50.7}{0.5}
    & \staverscore{32.2}{1.0} & \staverscore{34.6}{1.1}
    & \staverscore{47.5}{4.9} & \staverscore{59.2}{4.8}
    & \staverscore{45.2}{2.5} \\
    
    \bottomrule
  \end{tabular}%
  }
  \endgroup
  \vspace{-15pt}
\end{table*}

\vspace{-5pt}
\subsection{Ablation Study (RQ4)}
\vspace{-3pt}
\label{ablation_study}
To further evaluate the contributions of stochastic routing and prior term to model performance, we train models with stochastic router \(R_{\mathrm{stoch}}\) replaced by deterministic Top-\(k\) routing, \(\mathcal{L}_{\mathrm{prior}}\) replaced by the conventional auxiliary loss \(\mathcal{L}_{\mathrm{aux}}\), or both. We then evaluate the model on downstream tasks.

\vspace{-0.05in}
\textbf{Finding 8. The combination of stochastic routing with $\mathcal{L}_{\mathrm{prior}}$ enhances model performance.} As shown in Table~\ref{tab:staver-ablation}, \texttt{StaVER} achieves the highest accuracy on all eight benchmarks. Replacing \(R_{\mathrm{stoch}}\) reduces average accuracy from 47.7 to 45.3, leaving only a marginal improvement over the conventional baseline of 45.2. This indicates that retaining the prior alone with deterministic routing recovers little of \texttt{StaVER}’s average performance gain. Replacing \(\mathcal{L}_{\mathrm{prior}}\) while retaining stochastic routing lowers average accuracy to 45.8. Although this variant outperforms the conventional baseline on every benchmark, it consistently falls below the full model, further supporting the benefit of the prior regularization analyzed earlier. Jointly replacing both components reduces average accuracy by 2.5 points to 45.2. These comparisons support using stochastic routing together with prior regularization to achieve the strongest downstream performance. We further conduct sensitivity analyses of hyperparameters in \texttt{StaVER}, with detailed discussions provided in Appendix~\ref{app:hyperparameter_sensitivity}.

\vspace{-7pt}
\section{Related Work}
\vspace{-5pt}
\textbf{Probabilistic Routing.} \citet{shazeer2017outrageously} introduce noise into routing scores before Top-\(k\) selection. To address the non-differentiability of Top-\(k\) routing, SparseMixer~\citep{liu2023sparse} uses a midpoint approximation to estimate routing gradients, while GRIN~\citep{liu2024grin} extends this approach with masked expert sampling and higher-order gradient estimation. ProbMoE~\citep{zhao2026probmoe} samples cardinality-constrained expert subsets and estimates routing gradients through exact expert-selection marginals. DirMoE~\citep{vahidi2026dirmoe} models expert activation and combination weights separately with Bernoulli and Dirichlet distributions. More recently, \citet{li2026variational} introduce Bayesian inference over selection-space through an additional inference network to estimate predictive uncertainty. We instead formulate routing itself as variational inference to improve routing stability during pretraining, without an additional inference module or extra expert computation.

\textbf{Load Balancing.} Load-balancing losses encourage balanced expert utilization in MoEs~\citep{lepikhin2020gshard,fedus_switch_2022}. Strong balancing penalties can interfere with task optimization, motivating alternatives such as load-dependent routing biases~\citep{wang2024auxiliary} and additional objectives for expert specialization~\citep{guo2026advancingexpertspecializationbetter}. Our method applies prior matching to the batch-averaged distribution used for Monte Carlo expert sampling. This regularizes expected expert selection frequencies while allowing individual tokens to favor different experts.

\vspace{-7pt}
\section{Conclusion}
\vspace{-5pt}
\label{sec:conclusion and limitation}
In this work, we present \texttt{StaVER}, a unified probabilistic framework for stable and balanced MoE routing. Through variational inference, \texttt{StaVER} addresses instability induced by hard Top-$k$ selection unifies language modeling and load balancing in one variational objective. Experiments show consistent performance gains and improved routing stability with reduced training FLOPs, supporting the proposed method as an effective approach towards stable and efficient MoE training.

\section{AI use statement}
In this work, we used generative AI tools to implement methods and to design or provide feedback on research methodology or experiments. We have not used generative AI tools to generate synthetic datasets, help develop theoretical models or conceptual frameworks, formulate mathematical claims, provide critical ingredients for proving mathematical claims, assist in writing proofs, propose or refine hypotheses, assist with translation, clean and reformat datasets, support qualitative and thematic data analysis, or interpret results. Additionally, we used generative AI tools to draft parts of the research paper, edit the paper to improve readability, identify relevant literature, source and search for information, create or edit software code, and create or modify scientific figures or images.

We have reviewed all AI-assisted work. We evaluated AI-assisted methodological and experimental suggestions for scientific validity and relevance to our research objectives. We checked the manuscript for accuracy and clarity, verified citations against the original sources, and confirmed that cited works support the associated statements. We inspected and tested AI-assisted code for correctness and consistency with the described methods. We checked scientific visualizations against the underlying data and results, including their labels, scales, and captions. We take responsibility for the final content of this work, including text, claims, or artifacts produced with the aid of generative AI.

\bibliography{iclr2027_conference}
\bibliographystyle{iclr2027_conference}

\newpage
\appendix

\begin{center}
    {\bf\Large Appendix}
\end{center}

\startcontents[sections]
\printcontents[sections]{l}{1}{\setcounter{tocdepth}{3}}

\newpage

\begin{figure}
    \centering
    \includegraphics[width=\linewidth]{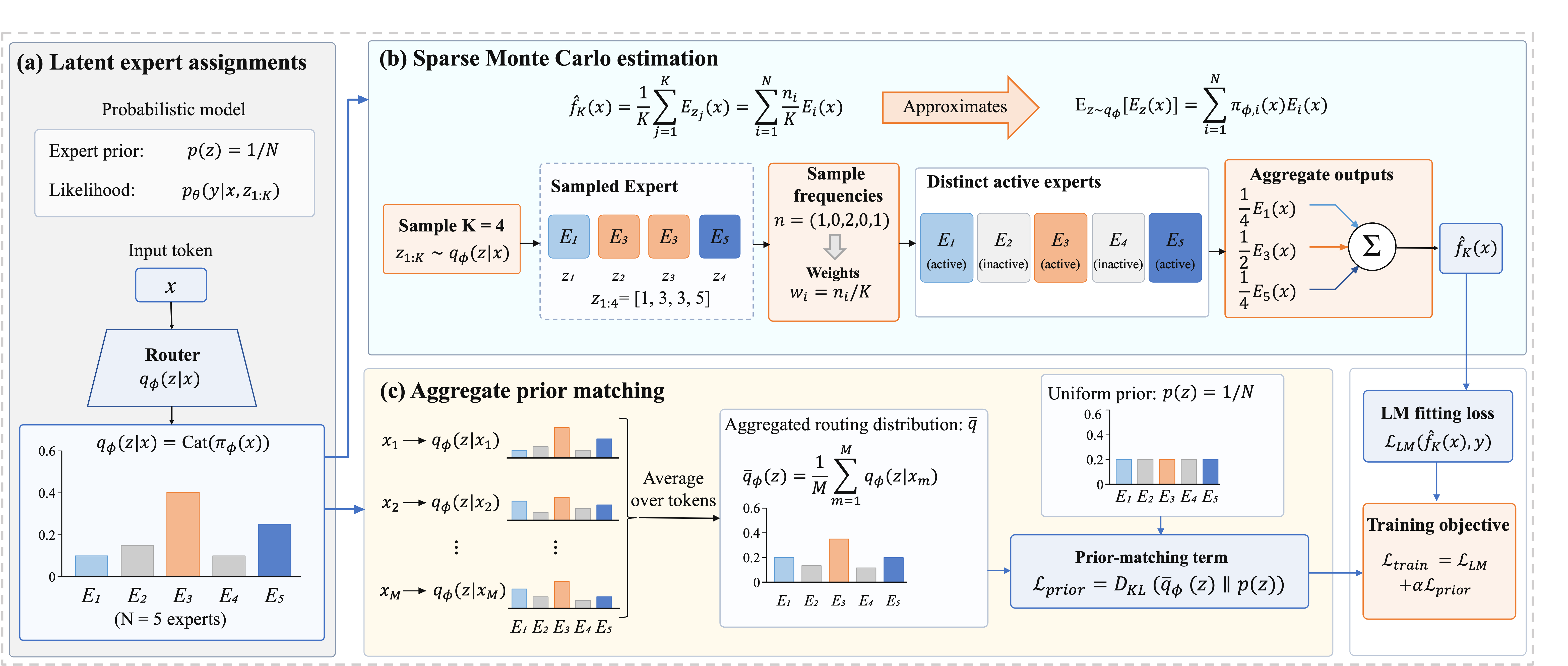}
    \caption{\textbf{Overview of our MoE framework from a Bayesian perspective.}
\textbf{(a)} Expert assignments are modeled as latent variables with a uniform prior, and the router parameterizes a variational distribution $q_\phi(z \mid x)$.
\textbf{(b)} We sample $K$ expert indices with replacement and aggregate distinct expert outputs by relative sampling frequency, yielding a sparse Monte Carlo estimate of the expected MoE output.
\textbf{(c)} Aggregate prior matching regularizes the routing distribution averaged across tokens toward the uniform prior. Training combines the language modeling and prior-matching losses.}
    \label{fig:staver}
\end{figure}
\section{Algorithm}
\label{app:alg}
The forward pass of \texttt{StaVER} is illustrated in Algorithm~\ref{alg:forward_single_moe}. During training, this procedure is applied at each MoE layer to compute both the language modeling loss and the prior-matching loss. In the backward pass, gradients are propagated through the soft Gumbel logits, enabling efficient end-to-end training.
\begin{algorithm}[h]
\caption{Forward Pass of a \texttt{StaVER} Layer}
\label{alg:forward_single_moe}

\KwIn{
Token representations $X=(x_b)_{b=1}^{B}$;
number of experts $N$;
number of samples $K$;
temperature $\tau>0$;
router $r_\phi(\cdot)$;
experts $\{E_n(\cdot)\}_{n=1}^{N}$
}
\KwOut{
Layer outputs $\{\hat f_K(x_b)\}_{b=1}^{B}$ and
prior-matching loss $\mathcal{L}_{\mathrm{prior}}$
}

\For{$b \gets 1$ \KwTo $B$}{
    $x \gets x_b$\;

    Compute router logits
    $\ell_\phi(x) \gets r_\phi(x) \in \mathbb{R}^{N}$\;

    Compute routing probabilities
    $\pi_\phi(x)
      \gets \operatorname{softmax}\!\bigl(\ell_\phi(x)\bigr)
      \in \Delta^{N-1}$\;

    \For{$j \gets 1$ \KwTo $K$}{
        Sample $g_{j,n} \sim \operatorname{Gumbel}(0,1)$
        independently for $n=1,\ldots,N$\;

        Compute the relaxed categorical sample
        \[
        \tilde z_{j,n}
        \gets
        \frac{
            \exp\!\left(
                \bigl(\log \pi_{\phi,n}(x)+g_{j,n}\bigr)/\tau
            \right)
        }{
            \displaystyle
            \sum_{m=1}^{N}
            \exp\!\left(
                \bigl(\log \pi_{\phi,m}(x)+g_{j,m}\bigr)/\tau
            \right)
        },
        \qquad n=1,\ldots,N.
        \]

        Compute the hard assignment $
        z_j^{\mathrm{hard}}
        \gets
        \operatorname{onehot}\!\left(
            \argmax_n \tilde z_{j,n}
        \right)$.

        Apply the straight-through estimator $
        z_j
        \gets
        \operatorname{sg}\!\left(
            z_j^{\mathrm{hard}}-\tilde z_j
        \right)
        +\tilde z_j$\;
    }

    Compute the Monte Carlo MoE output $
    \hat f_K(x_b)
    \gets
    \frac{1}{K}
    \sum_{j=1}^{K}
    \sum_{n=1}^{N}
    z_{j,n}E_n(x_b).$
}

Compute the aggregated routing probabilities $\bar{\pi}_{\phi,n}
\gets
\frac{1}{B}
\sum_{b=1}^{B}
\pi_{\phi,n}(x_b), n=1,\ldots,N.$

Compute the prior-matching loss $
\mathcal{L}_{\mathrm{prior}}
\gets
\sum_{n=1}^{N}
\bar{\pi}_{\phi,n}
\log\!\left(
    \frac{\bar{\pi}_{\phi,n}}{1/N}
\right).$

\Return{
$\{\hat f_K(x_b)\}_{b=1}^{B}$ and
$\mathcal{L}_{\mathrm{prior}}$
}\;
\end{algorithm}

\section{Detailed Methods}
\label{app:proof}

\subsection{Instability of hard Top-$k$ routing}
\label{app:topk-instability}

Hard Top-$k$ routing selects experts according to their rank. Its behavior
therefore depends most strongly on the two experts at the selection boundary, i.e., the lowest-ranked selected expert and the highest-ranked unselected expert.
If their logits are close, a small change in the router can exchange their
positions, even when the remaining logits change only slightly. This section
makes that observation precise for perturbations to a router gradient.

As in Section~\ref{sec:routing-instability}, fix a token representation $x\ne 0$ and consider the
linear router $r_W(x)=Wx$. Let $\mathcal S_k(W,x)$ denote its selected expert
set. Write $a$ for the expert with the $k$-th largest logit and $b$ for the
expert with the $(k+1)$-th largest logit, and assume their boundary margin is
positive:
\[
    \Delta_k(x)
    =(e_a-e_b)^\top Wx>0.
\]
The positive margin makes the selected set unambiguous at the reference
router. Since softmax preserves the ordering of logits, the same selected
set would be obtained by ranking routing probabilities.

To connect this margin to training, recall the two updates in
Eq.~\ref{eq:gradient_perturbed_update}. We take the update without gradient perturbation,
$W=W^{(n+1)}$, as the reference router. An additive gradient
perturbation $\xi$ then produces $\widehat W=W-\eta\xi$, where
$\eta>0$. We first ask when this perturbation is sufficient to exchange
the two boundary experts. We then ask for the smallest perturbation norm
that can change the selected set at all.

\begin{lem}[Sufficient condition for a Top-$k$ routing change]
\label{lem:topk-boundary-crossing}
Under the definitions above, if
\[
    \eta\big\langle\xi,(e_a-e_b)x^\top\big\rangle_F
    >\Delta_k(x),
\]
then $\mathcal S_k(\widehat W,x)\ne\mathcal S_k(W,x)$.
\end{lem}

The condition compares the original boundary margin with the component
of the gradient perturbation that closes it. A perturbation in another
direction may have little effect on this particular pair, regardless of
its overall norm.

\begin{proof}
We examine the logits of the two experts on opposite sides of the
reference selection boundary. At the perturbed router, their gap is
\begin{align*}
    (e_a-e_b)^\top\widehat W x
    &=(e_a-e_b)^\top(W-\eta\xi)x\\
    &=\Delta_k(x)
      -\eta\big\langle\xi,(e_a-e_b)x^\top\big\rangle_F.
\end{align*}
The stated inequality makes this gap negative, so $b$ ranks above $a$
after the perturbation. Because $a$ was selected and $b$ was not, they
cannot both retain their original membership in a Top-$k$ set. Hence
the selected set changes. This gives the sufficient condition stated
as Eq.~\ref{eq:routing-change-condition} in the main text.
\end{proof}

Equation~\ref{eq:routing-change-condition} identifies a direction that causes a change, but it does
not yet quantify how large a perturbation must be. For that purpose,
we measure perturbations using the Frobenius norm. Every change to the
selected set requires at least one expert selected at $W$ to exchange
rank with an expert unselected at $W$. The smallest reference logit gap
among such pairs is $\Delta_k(x)$, attained by $(a,b)$. The next lemma
shows that this pair determines the distance to the nearest selection
boundary.

\begin{lem}[Distance to a Top-$k$ selection boundary]
\label{lem:topk-perturbation-radius}
For the fixed $x\ne0$ and $\eta>0$ above, let $\rho_{\mathrm{grad}}(x)$
be the infimum of $\|\xi\|_F$ over gradient perturbations for which
$\mathcal S_k(W-\eta\xi,x)\ne\mathcal S_k(W,x)$. Then
\[
    \rho_{\mathrm{grad}}(x)
    =\frac{\Delta_k(x)}{\sqrt{2}\eta\|x\|_2}.
\]
The same value is the minimum norm required to reach a boundary
between a selected and an unselected expert.
\end{lem}

\begin{proof}
We first establish a lower bound that applies to every possible
selected--unselected exchange. Take
$i\in\mathcal S_k(W,x)$ and $j\notin\mathcal S_k(W,x)$, and define their
reference gap by
\[
    d_{ij}(x)=(e_i-e_j)^\top Wx.
\]
By the definitions of $a$ and $b$,
$d_{ij}(x)\ge\Delta_k(x)$. To make $i$ and $j$ tie at the perturbed
router, the perturbation must satisfy
\[
    \eta\big\langle\xi,(e_i-e_j)x^\top\big\rangle_F=d_{ij}(x).
\]
Cauchy--Schwarz, together with
$\|(e_i-e_j)x^\top\|_F=\sqrt{2}\|x\|_2$, therefore gives
\[
    \|\xi\|_F
    \ge\frac{d_{ij}(x)}{\sqrt{2}\eta\|x\|_2}
    \ge\frac{\Delta_k(x)}{\sqrt{2}\eta\|x\|_2}.
\]
Any change to the selected set must cross at least one such boundary,
so this is also a lower bound on the required norm.

We next show that the bound can be reached. Choose a perturbation
aligned with the boundary pair:
\[
    \xi^\star
    =\frac{\Delta_k(x)}{2\eta\|x\|_2^2}
      (e_a-e_b)x^\top.
\]
Its effect on the gap is
\[
    \eta\big\langle\xi^\star,(e_a-e_b)x^\top\big\rangle_F
    =\Delta_k(x),
\]
so $a$ and $b$ tie. Moreover,
\[
    \|\xi^\star\|_F
    =\frac{\Delta_k(x)}{\sqrt{2}\eta\|x\|_2},
\]
which attains the lower bound.

For every sufficiently small $\delta>0$,
$\xi^\star+\delta$ strictly reverses the ordering of $a$ and $b$.
Its norm approaches $\|\xi^\star\|_F$ as $\delta\rightarrow0$.
Consequently, the minimum distance to a selection boundary and the
infimum norm for a strict support change have the same value. This is
Eq.~\ref{eq:gradient-perturbation-radius} in the main text.
\end{proof}
\subsection{Stability of stochastic routing under gradient perturbations}
\label{app:stochastic-routing-stability}

Section~\ref{app:topk-instability} shows that hard Top-$k$ routing can
change its selected expert set discontinuously when a perturbation crosses
a selection boundary. We now examine how the same gradient perturbation
affects stochastic routing.

As in Section~\ref{app:topk-instability}, fix a token representation
$x\ne 0$ and consider the linear router $r_W(x)=Wx$. Let
\[
    \pi_W(x)=\operatorname{softmax}(Wx)
\]
denote the corresponding routing distribution. The perturbed routing distribution is therefore $\pi_{\widehat W}(x)=\operatorname{softmax}(\widehat W x)$.

Stochastic routing samples expert assignments from these distributions.
Consequently, its expected expert-selection frequencies change from
$\pi_W(x)$ to $\pi_{\widehat W}(x)$. We measure this change using their
total variation distance:
\[
    D_{\mathrm{stoch}}(x)
    :=\frac{1}{2}
      \left\|\pi_{\widehat W}(x)-\pi_W(x)\right\|_1.
\]
This quantity concerns the underlying routing distributions rather than
the random difference between two finite collections of sampled experts.
It therefore captures how the expected selection frequencies respond to
the perturbation.

The argument proceeds in three parts. We first establish a Lipschitz
property of the softmax mapping. We then use it to control
$D_{\mathrm{stoch}}(x)$ in terms of $\|\xi\|_F$. Finally, we apply the
boundary construction from Section~\ref{app:topk-instability} to compare
the continuous change in stochastic routing with the discrete change in
hard Top-$k$ routing.

\begin{lem}[Softmax stability under logit perturbations]
\label{lem:softmax-stability}
For any $u,v\in\mathbb R^N$,
\[
    \left\|
        \operatorname{softmax}(v)
        -\operatorname{softmax}(u)
    \right\|_1
    \le \|v-u\|_\infty.
\]
\end{lem}

This lemma states that softmax does not amplify a change in logits when
the input and output changes are measured using the
$\ell_\infty$ and $\ell_1$ norms, respectively. It provides the
continuity needed to distinguish stochastic routing from hard Top-$k$
selection.

\begin{proof}
We connect $u$ and $v$ by the line segment
\[
    u_t=u+t(v-u),
    \qquad t\in[0,1],
\]
and define
\[
    p_t=\operatorname{softmax}(u_t).
\]
The softmax Jacobian along this path is
\[
    J_t=\operatorname{diag}(p_t)-p_tp_t^\top.
\]

For any $h\in\mathbb R^N$, let $\mu_t=p_t^\top h$. The $i$-th coordinate
of $J_th$ is $p_{t,i}(h_i-\mu_t)$, and hence
\[
    \|J_th\|_1
    =\sum_{i=1}^N p_{t,i}|h_i-\mu_t|.
\]
The expression on the right is the mean absolute deviation of a random
variable that takes the value $h_i$ with probability $p_{t,i}$. Since
each $h_i$ lies in
$[-\|h\|_\infty,\|h\|_\infty]$, its mean absolute deviation is at most
$\|h\|_\infty$. Therefore,
\[
    \|J_th\|_1\le \|h\|_\infty.
\]

Applying the fundamental theorem of calculus along the path gives
\begin{align*}
    \operatorname{softmax}(v)-\operatorname{softmax}(u)
    &=\int_0^1 J_t(v-u)\,dt.
\end{align*}
Taking the $\ell_1$ norm and using the preceding Jacobian bound, we obtain
\begin{align*}
    \left\|
        \operatorname{softmax}(v)-\operatorname{softmax}(u)
    \right\|_1
    &\le
      \int_0^1\|J_t(v-u)\|_1\,dt\\
    &\le
      \int_0^1\|v-u\|_\infty\,dt\\
    &=\|v-u\|_\infty.
\end{align*}
This proves the result.
\end{proof}

We can now translate this general softmax property into a bound on the
change in the stochastic routing distribution. The next lemma makes
explicit how the router perturbation $\xi$ changes the logits.

\begin{lem}[Stability of the stochastic routing distribution]
\label{lem:stochastic-routing-perturbation}
For the reference router $W$ and perturbed router
$\widehat W=W-\eta\xi$,
\[
    D_{\mathrm{stoch}}(x)
    \le
    \frac{\eta}{2}\|\xi\|_F\|x\|_2.
\]
\end{lem}

The bound is linear in the perturbation norm. Thus, with $x$ and $\eta$
fixed, the change in the stochastic routing distribution converges to
zero whenever the gradient perturbation converges to zero.

\begin{proof}
Let
\[
    u=Wx,
    \qquad
    \widehat u=\widehat W x.
\]
Because $\widehat W=W-\eta\xi$, their difference is
\[
    \widehat u-u=-\eta\xi x.
\]
Applying Lemma~\ref{lem:softmax-stability} yields
\begin{align*}
    D_{\mathrm{stoch}}(x)
    &=
      \frac{1}{2}
      \left\|
          \operatorname{softmax}(\widehat u)
          -\operatorname{softmax}(u)
      \right\|_1\\
    &\le
      \frac{1}{2}\|\widehat u-u\|_\infty=
      \frac{\eta}{2}\|\xi x\|_\infty\\
    &\le
      \frac{\eta}{2}\|\xi x\|_2\le
      \frac{\eta}{2}\|\xi\|_F\|x\|_2.
\end{align*}
The final inequality follows from the compatibility of the Frobenius and
Euclidean norms. This proves Eq.~\ref{eq:mc_gradient_bound}.
\end{proof}
The bound applies to any perturbation. To establish the remaining
claims of Proposition~\ref{prop:mc_gradient_robustness}, we choose one that crosses the nearest
hard Top-$k$ boundary. Let $a$, $b$, $\Delta_k(x)$, and
$\rho_{\mathrm{grad}}(x)$ be as defined in Section~\ref{app:topk-instability}. In
particular, assume $\Delta_k(x)>0$ and $1\le k<N$.

\begin{lem}[Stochastic routing at a Top-$k$ boundary crossing]
\label{lem:stochastic-routing-boundary-crossing}
For every $\epsilon>0$, there exists a gradient perturbation
$\xi$ such that
\[
    \|\xi\|_F
    =\rho_{\mathrm{grad}}(x)+\epsilon
\]
and
\[
    \mathcal S_k(W-\eta\xi,x)
    \ne\mathcal S_k(W,x).
\]
Under this same perturbation,
\[
    D_{\mathrm{stoch}}(x)
    \le
    \frac{\Delta_k(x)}{2\sqrt{2}}
    +\frac{\eta\epsilon}{2}\|x\|_2.
\]
\end{lem}

\begin{proof}
We begin with the direction that reaches the nearest boundary in
Section~\ref{app:topk-instability}, and extend the perturbation slightly in that
direction. Set
\[
    \xi
    :=
    \left(
        \frac{\Delta_k(x)}{2\eta\|x\|_2^2}
        +\frac{\epsilon}{\sqrt{2}\|x\|_2}
    \right)(e_a-e_b)x^\top.
\]
Because
$\|(e_a-e_b)x^\top\|_F=\sqrt{2}\|x\|_2$, its norm is
\begin{align*}
    \|\xi\|_F
    &=
    \frac{\Delta_k(x)}
         {\sqrt{2}\eta\|x\|_2}
    +\epsilon\\
    &=\rho_{\mathrm{grad}}(x)+\epsilon.
\end{align*}

We next show that the perturbation changes the selected set.
The reduction in the logit gap between $a$ and $b$ is
\begin{align*}
    \eta
    \big\langle
        \xi,(e_a-e_b)x^\top
    \big\rangle_F
    &=
    \Delta_k(x)
    +\sqrt{2}\eta\epsilon\|x\|_2\\
    &>\Delta_k(x).
\end{align*}
The sufficient condition in Lemma~\ref{app:topk-instability} therefore applies:
\[
    \mathcal S_k(W-\eta\xi,x)
    \ne\mathcal S_k(W,x).
\]

Finally, we use
Lemma~\ref{lem:stochastic-routing-perturbation} for the same
$\xi$. By the expression for
$\rho_{\mathrm{grad}}(x)$ in Lemma~\ref{app:stochastic-routing-stability},
\begin{align*}
    D_{\mathrm{stoch}}(x)
    &\le
    \frac{\eta}{2}\|\xi\|_F\|x\|_2\\
    &=
    \frac{\eta}{2}
    \bigl(\rho_{\mathrm{grad}}(x)+\epsilon\bigr)\|x\|_2\\
    &=
    \frac{\Delta_k(x)}{2\sqrt{2}}
    +\frac{\eta\epsilon}{2}\|x\|_2.
\end{align*}
\end{proof}
For fixed $x\ne0$ and $\eta>0$, the bound in the final lemma
approaches zero as $\Delta_k(x)$ and $\epsilon$ approach zero.
Nevertheless, every constructed perturbation with $\epsilon>0$
changes the hard Top-$k$ selected set. Thus the routing
distribution can change by a vanishing amount under a perturbation
that crosses a hard selection boundary.

\subsection{Variational motivation for the training objective}
\label{app:variational-objective}

Section~\ref{sec:variational_routing} introduces latent expert
assignments to connect stochastic routing with variational
inference. For a training pair $(x_m,y_m)$, the likelihood in
Eq.~\ref{eq:sample_likelihood} evaluates the prediction made
using sampled assignments $z_{1:K}$. The posterior in
Eq.~\ref{eq:routing_posterior} describes the assignments after
observing $y_m$. Because this posterior is generally
intractable, Eq.~\ref{eq:joint_variational} uses a factorized
routing distribution to approximate it.

We first derive the exact negative evidence lower bound (ELBO)
associated with this approximation. We then examine what its
prior term encourages. That examination motivates the
aggregated-prior objective in Eq.~\ref{eq:thm} and explains
its load-balancing term in Eq.~\ref{eq:kl_balance}.

For brevity, write
\[
    q_m(z_{1:K})
    :=q_\phi(z_{1:K}\mid x_m)
    =\prod_{j=1}^K q_\phi(z_j\mid x_m),
    \qquad
    p(z_{1:K})
    =\prod_{j=1}^K p(z_j).
\]
We assume that $p(z=i)>0$ for every expert $i$, so the KL
divergences below are finite.

\begin{lem}[Exact variational objective]
\label{lem:exact-variational-objective}
For fixed model parameters $\theta$, minimizing the empirical
posterior KL in Eq.~\ref{eq:var_obj} with respect to $\phi$
is equivalent, up to an additive term independent of $\phi$,
to minimizing
\begin{align}
    \mathcal L_{\mathrm{ELBO}}
    &:=
    -\frac{1}{M}\sum_{m=1}^M
      \mathbb E_{z_{1:K}\sim q_m}
      \log p_\theta(y_m\mid x_m,z_{1:K})
      \nonumber\\
    &\quad+
      \frac{K}{M}\sum_{m=1}^M
      D_{\mathrm{KL}}
      \bigl(q_\phi(z\mid x_m)\|p(z)\bigr).
    \label{eq:appendix-exact-elbo}
\end{align}
By Eq.~\ref{eq:sample_likelihood}, the likelihood in the
first term can also be written as
$p_\theta(y_m\mid\hat f_K(x_m;z_{1:K}))$.
\end{lem}

The first term fits the prediction target under sampled expert
assignments. The second compares each example's routing
distribution with the prior. Its coefficient is $K$ because
the variational distribution contains $K$ independently
sampled assignments.

\begin{proof}
We start with one training pair. Substituting Bayes' rule from
Eq.~\ref{eq:routing_posterior} into its posterior KL gives
\begin{align*}
    &D_{\mathrm{KL}}
      \bigl(
        q_m(z_{1:K})
        \|p_\theta(z_{1:K}\mid x_m,y_m)
      \bigr)\\
    &\quad=
      \mathbb E_{q_m}
      \log
      \frac{q_m(z_{1:K})}
           {p_\theta(z_{1:K}\mid x_m,y_m)}\\
    &\quad=
      -\mathbb E_{q_m}
       \log p_\theta(y_m\mid x_m,z_{1:K})\\
    &\qquad+
      D_{\mathrm{KL}}
      \bigl(q_m(z_{1:K})\|p(z_{1:K})\bigr)
      +\log p_\theta(y_m\mid x_m).
\end{align*}
The final term does not depend on $\phi$. Hence the first two
terms determine the minimization with respect to the
variational parameters.

We next use the factorization in
Eq.~\ref{eq:joint_variational} and the factorized prior.
Since each sampled assignment has the same routing
distribution,
\begin{align*}
    D_{\mathrm{KL}}
    \bigl(q_m(z_{1:K})\|p(z_{1:K})\bigr)
    &=
    \sum_{j=1}^K
    D_{\mathrm{KL}}
    \bigl(q_\phi(z_j\mid x_m)\|p(z_j)\bigr)\\
    &=
    K D_{\mathrm{KL}}
    \bigl(q_\phi(z\mid x_m)\|p(z)\bigr).
\end{align*}
Averaging over the $M$ training pairs proves
Eq.~\ref{eq:appendix-exact-elbo}.
\end{proof}

We now examine the effect of the token-level prior penalty in
Eq.~\ref{eq:appendix-exact-elbo}. Define the aggregated
routing distribution, as in Proposition~\ref{prop:obj}, by
\[
    \bar q_\phi(z)
    :=\frac{1}{M}
      \sum_{m=1}^M q_\phi(z\mid x_m).
\]
For each $m$, split the logarithm in the token-level KL:
\[
    \log\frac{q_\phi(z\mid x_m)}{p(z)}
    =
    \log\frac{q_\phi(z\mid x_m)}{\bar q_\phi(z)}
    +
    \log\frac{\bar q_\phi(z)}{p(z)}.
\]
Taking the expectation under $q_\phi(z\mid x_m)$ and
averaging over $m$ yields
\begin{align}
    &\frac{1}{M}\sum_{m=1}^M
      D_{\mathrm{KL}}
      \bigl(q_\phi(z\mid x_m)\|p(z)\bigr)
      \nonumber\\
    &\quad=
      \frac{1}{M}\sum_{m=1}^M
      D_{\mathrm{KL}}
      \bigl(q_\phi(z\mid x_m)\|\bar q_\phi(z)\bigr)
      \nonumber\\
    &\qquad+
      \frac{1}{M}\sum_{m=1}^M\sum_z
      q_\phi(z\mid x_m)
      \log\frac{\bar q_\phi(z)}{p(z)}.
    \label{eq:appendix-kl-decomposition-step}
\end{align}
Using
$M^{-1}\sum_m q_\phi(z\mid x_m)=\bar q_\phi(z)$
in the last term gives
\begin{align}
    &\frac{1}{M}\sum_{m=1}^M
      D_{\mathrm{KL}}
      \bigl(q_\phi(z\mid x_m)\|p(z)\bigr)
      \nonumber\\
    &\quad=
      D_{\mathrm{KL}}
      \bigl(\bar q_\phi(z)\|p(z)\bigr)
      +
      \frac{1}{M}\sum_{m=1}^M
      D_{\mathrm{KL}}
      \bigl(q_\phi(z\mid x_m)\|\bar q_\phi(z)\bigr).
    \label{eq:appendix-kl-decomposition}
\end{align}

The second term in Eq.~\ref{eq:appendix-kl-decomposition}
has a useful interpretation. Let $T$ be a uniformly sampled
index from $\{1,\ldots,M\}$, and then sample an expert
assignment according to
$Z\mid T=m\sim q_\phi(z\mid x_m)$. The marginal
distribution of $Z$ is $\bar q_\phi(z)$. By the definition
of mutual information,
\begin{equation}
    I_\phi(T;Z)
    =
    \frac{1}{M}\sum_{m=1}^M
    D_{\mathrm{KL}}
    \bigl(q_\phi(z\mid x_m)\|\bar q_\phi(z)\bigr).
    \label{eq:appendix-routing-mi}
\end{equation}
Combining Eqs.~\ref{eq:appendix-exact-elbo},
\ref{eq:appendix-kl-decomposition}, and
\ref{eq:appendix-routing-mi}, we can express the exact
negative ELBO as
\begin{equation}
    \mathcal L_{\mathrm{ELBO}}
    =
    \mathcal L_{\mathrm{LM}}
    +K D_{\mathrm{KL}}
      \bigl(\bar q_\phi(z)\|p(z)\bigr)
    +K I_\phi(T;Z),
    \label{eq:appendix-elbo-mi}
\end{equation}
where $\mathcal L_{\mathrm{LM}}$ is the expected negative
log-likelihood defined in Eq.~\ref{eq:thm}.

Equation~\ref{eq:appendix-elbo-mi} separates two effects of
the exact prior penalty. The aggregated KL encourages the
average routing distribution to match the prior. The
mutual-information term measures how much observing an
expert assignment reveals about the training example that
produced it. When routing distributions differ strongly
across examples, this term is large. Penalizing it therefore
discourages input-dependent routing preferences.

This matters for expert specialization. The prediction loss
can favor different experts for different examples, but the
mutual-information penalty pulls their routing distributions
toward the same aggregate. For instance, under a uniform
prior, assigning every example an approximately uniform
routing distribution makes the mutual-information term
small, even though those distributions express little
example-specific preference. The exact ELBO must balance
this pressure against the prediction loss.

Therefore, the objective in Proposition~\ref{prop:obj} retains the aggregated
prior-matching term but does not explicitly penalize
$I_\phi(T;Z)$. Different examples can therefore develop
different, potentially sharp expert preferences while their
average routing distribution remains close to the prior.
The prediction loss still determines which assignments
are useful for each example. Additionally, we replaces the ELBO's fixed coefficient $K$ on aggregate prior matching with a tunable
coefficient $\alpha$:
\[
    \mathcal L_{\mathrm{train}}
    =
    \mathcal L_{\mathrm{LM}}
    +\alpha D_{\mathrm{KL}}
      \bigl(\bar q_\phi(z)\|p(z)\bigr).
\]

Finally, we specialize the prior to the uniform
distribution used in Section~\ref{sec:variational_routing}.

\begin{lem}[Uniform-prior matching]
\label{lem:uniform-prior-matching}
Let $p(z=i)=1/N$ for $i=1,\ldots,N$, and define
\[
    \bar\pi_{\phi,i}
    :=
    \frac{1}{M}\sum_{m=1}^M\pi_{\phi,i}(x_m)
    =\bar q_\phi(z=i).
\]
Then
\[
    D_{\mathrm{KL}}
    \bigl(\bar q_\phi(z)\|p(z)\bigr)
    =
    \sum_{i=1}^N
    \bar\pi_{\phi,i}
    \log\frac{\bar\pi_{\phi,i}}{1/N}.
\]
This divergence is minimized exactly when
$\bar\pi_{\phi,i}=1/N$ for every $i$.
\end{lem}

The lemma concerns the average routing probabilities. Since an expert's expected sampling frequency equals its
routing probability, balancing these averages balances
expected expert assignments across the batch.

\begin{proof}
Substituting the uniform prior and
$\bar q_\phi(z=i)=\bar\pi_{\phi,i}$ into the definition of
KL divergence gives
\begin{align*}
    D_{\mathrm{KL}}
    \bigl(\bar q_\phi(z)\|p(z)\bigr)
    &=
    \sum_{i=1}^N
    \bar q_\phi(z=i)
    \log
    \frac{\bar q_\phi(z=i)}{p(z=i)}\\
    &=
    \sum_{i=1}^N
    \bar\pi_{\phi,i}
    \log\frac{\bar\pi_{\phi,i}}{1/N}.
\end{align*}
This proves Eq.~\ref{eq:kl_balance}. KL divergence is
nonnegative, with equality exactly when its two
distributions agree. For the uniform prior, equality holds
precisely when $\bar\pi_{\phi,i}=1/N$ for every expert.
\end{proof}
\subsection{Straight-Through Gumbel-Softmax}
\label{appen:ST_GUmbel}

A key challenge in our sampling-based router is that sampling from a categorical
distribution is not differentiable. To enable gradient-based optimization, we
use the straight-through Gumbel-Softmax estimator~\citep{jang_categorical_2017}. Given sampling distribution 
$\pi_\phi(x)=(\pi_{\phi,1}(x),\dots,\pi_{\phi,N}(x))^\top$, we sample independent
Gumbel noise variables $g_i\sim\mathrm{Gumbel}(0,1)$ and compute the relaxed
sample
\begin{equation}
\label{eq:gumbel}
    \tilde z_i
    =
    \frac{
        \exp((\log\pi_{\phi,i}(x)+g_i)/\tau)
    }{
        \sum_{j=1}^N
        \exp((\log\pi_{\phi,j}(x)+g_j)/\tau)
    },
    \qquad i=1,\dots,N,
\end{equation}
where $\tau>0$ is the temperature. During the forward pass, we discretize
$\tilde z$ into a one-hot vector using an $\arg\max$ operation, so that only one
expert is selected for each sample. During the backward pass, we use the
continuous relaxation $\tilde z$ to compute gradients. This straight-through
estimator allows the router to perform discrete expert sampling while remaining
trainable by backpropagation.

\textbf{Temperature annealing.} The temperature $\tau$ controls the sharpness of the relaxed categorical sample.
A larger $\tau$ produces smoother samples and encourages exploration among
experts, while a smaller $\tau$ makes the relaxed sample closer to a one-hot
categorical draw. In practice, we anneal $\tau$ during training. Using a larger
temperature in the early stage stabilizes optimization and prevents premature
router collapse, whereas gradually reducing $\tau$ encourages more discrete
expert selection and reduces the mismatch between training and inference. Experimental choice of $\tau$ is available in Appendix~\ref{app:hyperparameter_sensitivity}.

\section{Perturbing Types}
\label{app:pertub}

To systematically evaluate the robustness of MoE routing, we design three complementary perturbation settings that operate at different levels of the model pipeline. Following prior work, the first setting directly corrupts the input data by replacing tokens with synonyms which largely preserving the contextual meaning~\citep{wang2023large,singh2024robustness}. The second setting adds Gaussian noise to the input embeddings to introduce representation-level perturbations~\citep{zoph2022st}. The third setting injects random noise into the router parameters to simulate instability caused by noisy or out-of-distribution data~\citep{agarwal2022estimating,wu2022indistributioncompatibilityoutofdistributiondetection}. Together, these settings allow us to examine whether routing decisions remain stable under different types of perturbations.

\textbf{Input Data corruption.} \label{sec:data_corruption}Our goal is to examine whether minor token-level noise can lead to significant fluctuations in router selection, even when the contextual meaning of the input does not change substantially. To validate this, we first sample $5M$ tokens from the model’s pretraining dataset as the clean reference set, and then construct its corrupted counterpart by substituting selected tokens with synonym ones. This allows us to compare routing decisions before and after corruption and compute the routing change rate. During the experiment, we gradually increase the number of exchanged synonyms to approximately $1,000$ tokens, which are sampled uniformly from the validation context. This setting introduces direct token-level corruption without causing a significant semantic shift or distribution shift, allowing us to study router behavior under mild input noise.

\textbf{Input embedding perturbation.} Following prior work~\citep{zoph2022st}, we add Gaussian noise to the input embeddings and vary the noise variance within $[0,1]$. This setting directly tests whether the model can maintain stable routing and prediction performance when the input representation is slightly corrupted.

\textbf{Router parameter perturbation.} This setting evaluates the stability of the routing mechanism under distributional shifts. Prior work~\citep{agarwal2022estimating} suggests that out-of-distribution (OOD) data can increase gradient variance, potentially pushing model updates toward suboptimal directions and degrading performance. To simulate this effect, we vary random noise with variance in $[0,1]$ and inject the noise into the router parameters, thereby perturbing the router’s update direction. By directly disturbing the router, we examine whether the learned routing strategy remains robust under OOD-induced routing instability.

\section{Evaluation Metrics}
\label{app:evauation metrics}
\textbf{Expert Usage Entropy.}
We measure the diversity of expert utilization using the entropy of the empirical expert assignment distribution. Let $n_i$ denote the number of tokens assigned to expert $i$ within a batch or evaluation window, and let
$p_i = n_i / \sum_{j=1}^{N} n_j$ be the corresponding usage frequency, where $N$ is the number of experts. The expert usage entropy is defined as
\begin{equation}
H_{\mathrm{usage}} = - \sum_{i=1}^{N} p_i \log p_i .
\end{equation}
A higher entropy indicates that tokens are distributed more evenly across experts, suggesting better load balancing and less expert collapse. In contrast, a lower entropy means that routing decisions are concentrated on a small subset of experts, which may indicate under-utilization of model capacity or early specialization collapse. For comparison across models with different numbers of experts, we also report the normalized entropy $H_{\mathrm{usage}} / \log N$, which lies in $[0,1]$.

\textbf{Top-1 Expert Fraction.}
We further quantify routing concentration using the top-1 expert fraction, defined as the fraction of tokens assigned to the most frequently selected expert. Using the same empirical assignment distribution $p_i$, this metric is given by
\begin{equation}
F_{\mathrm{top1}} = \max_{i \in \{1,\ldots,N\}} p_i .
\end{equation}
A larger Top-$1$ expert fraction indicates that a dominant expert handles a large portion of tokens, reflecting imbalanced routing and possible expert collapse. A smaller value suggests that the router distributes tokens more evenly across experts. In the ideal balanced case, $F_{\mathrm{top1}}$ approaches $1/N$, while values close to $1$ indicate that almost all tokens are routed to a single expert.

\section{Baselines}
\label{app:baselines}
\textbf{GShard.}
GShard~\citep{lepikhin2020gshard} combines sparse expert routing with automatic sharding to support large-scale MoE training. Its router computes routing probabilities from token representations and selects a small subset of experts to process each token. The original formulation uses Top-2 routing, with expert capacity constraints limiting the number of tokens processed by each expert. An auxiliary load-balancing loss combines expert load with average routing probabilities to encourage more balanced expert utilization. GShard provides the conventional sparse routing baseline in our comparison.

\textbf{Switch Transformer.}
Switch Transformer~\citep{fedus_switch_2022} simplifies sparse routing by selecting a single expert for each token in its original formulation, reducing routing and communication costs. To improve numerical stability, it performs local router computations in float32 while retaining lower precision elsewhere in the model. This selective precision strategy stabilizes routing probability computation without requiring the entire model to use higher precision. It also employs an auxiliary load-balancing loss to encourage balanced expert utilization during training.

\textbf{StableMoE.}
StableMoE~\citep{dai_stablemoe_2022} addresses routing fluctuations through a two-stage training strategy. In the first stage, it learns a balanced routing strategy while distilling token-to-expert assignments into a lightweight router that is separate from the backbone model. In the second stage, it freezes the distilled router and uses it to determine expert selection throughout the remaining training. This separation prevents updates to the backbone representations from changing expert selection, allowing experts to receive consistent token-to-expert assignments during the second stage.

\textbf{DeepSeekMoE.}
DeepSeekMoE~\citep{dai2024deepseekmoe} promotes expert specialization through fine-grained expert segmentation and shared expert isolation. It divides each expert into smaller experts and activates more of them per token, increasing the flexibility of expert combinations while maintaining the expert computation budget. It also designates a subset of experts as shared experts that process every token, while the remaining experts are selected through sparse routing. The shared experts capture common knowledge across tokens, reducing the need for routed experts to learn redundant information and allowing them to focus on more specialized knowledge.

\textbf{Auxiliary-FreeMoE.}
Auxiliary-FreeMoE~\citep{wang2024auxiliary} balances expert load by adjusting expert selection without an auxiliary load-balancing loss. It adds an expert-specific bias to each routing score before Top-$k$ selection and updates these biases according to recent expert load. Biases are increased for underutilized experts and decreased for overloaded experts, encouraging more balanced token-to-expert assignments. These biases affect expert selection only; the selected expert outputs are weighted using the original routing scores. This mechanism controls expert utilization without introducing an additional load-balancing term into the training objective.

\section{Implementation Details}
\label{app:exp_detail}
All models are pretrained from scratch on 30B FineWeb-Edu tokens using the GPT-2 BPE tokenizer (50,257 tokens) and a context length of 2,048. We use 24-layer, decoder-only pre-norm Transformers with a hidden size of 1,024, 16 attention heads, RMSNorm, and tied input and output embeddings. Each feed-forward block is replaced by an MoE layer whose experts have an intermediate size of 4,096. Our 8-, 16-, and 32-expert configurations contain approximately 1.8B, 3.4B, and 6.6B parameters, respectively. We consider $K\in\{2,4,8\}$: Top-$K$ methods activate the $K$ highest-scoring experts, whereas our method draws $K$ samples from the learned categorical routing distribution.

Our method uses stochastic expert sampling during both training and testing; we do not replace sampling with deterministic Top-$K$ routing at inference. Each test forward pass therefore draws new expert assignments, with Gumbel noise sampled independently for every token, layer, sample, and forward pass. During training, we use a straight-through relaxation with discrete assignments in the forward pass and relaxed routing probabilities in the backward pass.

Training is conducted on four NVIDIA H100 GPUs using distributed data parallelism and \texttt{bfloat16} precision. We use 8 sequences per GPU and 8 gradient-accumulation steps, giving a global batch of 256 sequences (524,288 tokens) per update. Gradients are clipped to a norm of 1.0. Two-dimensional weight matrices are optimized with Muon using a learning rate of $2\times10^{-2}$ and momentum $0.95$; embeddings, normalization parameters, and other one-dimensional parameters use AdamW with a learning rate of $3\times10^{-4}$, $(\beta_1,\beta_2)=(0.9,0.95)$, $\epsilon=10^{-8}$, and weight decay $0.1$. We apply a 2\% linear warmup followed by cosine decay to 10\% of the peak learning rate.

The training objective combines next-token cross-entropy with the load-balancing objective associated with each routing method. We use the same load-balancing coefficient, $\alpha=0.2$, for all methods. For every baseline, we use the authors' original released code and perform a grid search over its method-specific hyperparameters, selecting the configuration with the best validation performance. The architecture, data, token budget, context length, $K$, hardware, and shared optimization settings are held fixed across methods.

\section{Additional Experiments}
\label{app:add_exp}
\subsection{Training Dynamics and Convergence Comparison}
\begin{figure}
    \centering
    \includegraphics[width=\linewidth]{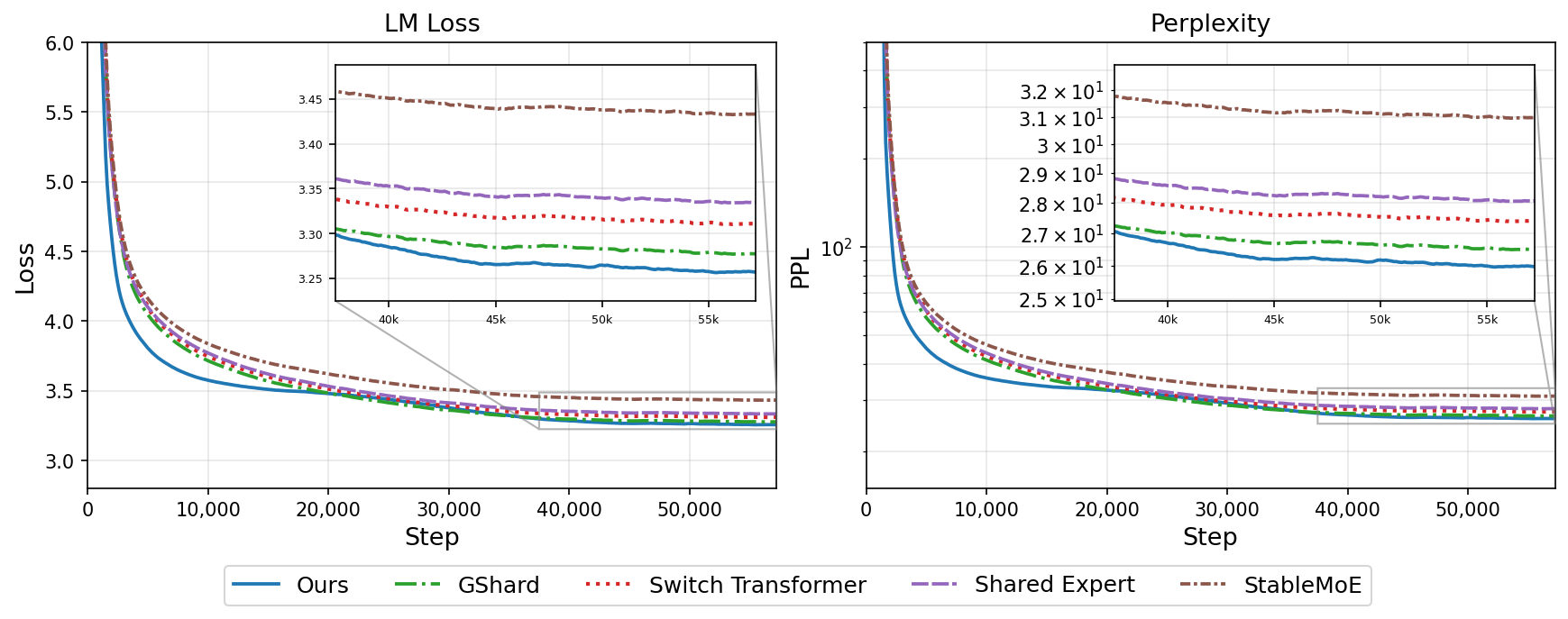}
    \caption{\textbf{Training dynamics across different MoE routing methods.} We compare NLL Loss and Perplexity with various baselines throughout training. Lower values indicate better performance. Our method consistently achieves lower NLL loss and perplexity, especially near convergence.}
    \label{fig:training_curve}
\end{figure}

In Figure~\ref{fig:training_curve}, we compare the training dynamics of different MoE routing methods in terms of NLL loss and perplexity. Overall, all methods exhibit a rapid decrease during the early training stage and gradually converge as training proceeds. Among them, our method consistently achieves the lowest NLL loss and perplexity throughout most of training, indicating more stable and efficient training. GShard and Switch Transformer show competitive performance but remain slightly worse than ours in the later stage. In contrast, Shared Expert(DeepseekMoE) and StableMoE converge to higher loss and perplexity values, suggesting less favorable training efficiency under the same setting. The zoomed-in regions further highlight the performance gap near convergence, where Gumbel-KLDiv maintains a clear advantage over other baselines. These results demonstrate that the proposed routing strategy not only improves final model quality but also provides an effective training paradigm.
\begin{table}[t]
\centering
\small
\setlength{\tabcolsep}{2.5pt}
\renewcommand{\arraystretch}{1.18}

\caption{\textbf{Downstream performance of MoE models pretrained on Dolma.} We report accuracy across eight downstream benchmarks for different MoE routing methods with 8 experts and 1.8B parameters. Bold values denote the best performance, underlined values denote the second-best performance, and arrows show the difference relative to GShard.
}

\label{tb:downstream}

\begin{adjustbox}{max width=\textwidth}
\begin{tabular}{l|l|cccccccc|c}
\toprule

\rowcolor{headerblue}
\textbf{Setting}
& \textbf{Method}
& \textbf{ARC-E}
& \textbf{PIQA}
& \textbf{SIQA}
& \textbf{WINO}
& \textbf{HELLA}
& \textbf{MNLI}
& \textbf{QNLI}
& \textbf{SST-2}
& \textbf{Avg.} \\

\midrule

& GShard
& \base{32.5}
& \base{53.0}
& \base{38.0}
& \base{47.8}
& \base{28.5}
& \base{33.8}
& \base{48.7}
& \base{52.0}
& \base{41.8} \\

\rowcolor{stripeblue}
\cellcolor{white}
& Switch Transformer
& \change{31.0}{\down{1.5}}
& \change{48.8}{\down{4.2}}
& \change{37.3}{\down{0.7}}
& \change{\best{49.7}}{\up{1.9}}
& \change{27.0}{\down{1.5}}
& \change{34.0}{\up{0.2}}
& \change{\best{52.7}}{\up{4.0}}
& \change{50.6}{\down{1.4}}
& \change{41.4}{\down{0.4}} \\

& StableMoE
& \change{33.1}{\up{0.6}}
& \change{54.2}{\up{1.2}}
& \change{38.5}{\up{0.5}}
& \change{48.0}{\up{0.2}}
& \change{29.0}{\up{0.5}}
& \change{34.1}{\up{0.3}}
& \change{49.2}{\up{0.5}}
& \change{52.7}{\up{0.7}}
& \change{42.4}{\up{0.6}} \\

\rowcolor{stripeblue}
\cellcolor{white}
& DeepSeekMoE
& \change{\second{34.0}}{\up{1.5}}
& \change{\second{55.1}}{\up{2.1}}
& \change{\second{39.0}}{\up{1.0}}
& \change{48.5}{\up{0.7}}
& \change{\second{29.7}}{\up{1.2}}
& \change{\second{34.5}}{\up{0.7}}
& \change{49.8}{\up{1.1}}
& \change{\second{53.4}}{\up{1.4}}
& \change{\second{43.0}}{\up{1.2}} \\

\multirow{-5}{*}{%
  \makecell[l]{\textbf{8 Experts}\\\textit{1.8B params}}}
& \textbf{Ours}
& \change{\best{39.0}}{\up{6.5}}
& \change{\best{60.8}}{\up{7.8}}
& \change{\best{41.4}}{\up{3.4}}
& \change{\second{48.9}}{\up{1.1}}
& \change{\best{32.8}}{\up{4.3}}
& \change{\best{35.0}}{\up{1.2}}
& \change{\second{50.5}}{\up{1.8}}
& \change{\best{58.6}}{\up{6.6}}
& \change{\best{45.9}}{\up{4.1}} \\

\bottomrule
\end{tabular}
\end{adjustbox}

\vspace{-0.15in}
\end{table}

\subsection{Performance across Pretraining Corpora}
\label{app:dolma}

To evaluate whether the benefits of our method extend across pretraining corpora, we conduct additional experiments on Dolma~\citep{soldaini2024dolma}. We use the 8-expert, 1.8B-parameter configuration and retain the same training token budget and other training settings as in the FineWeb-Edu~\citep{penedo2024finewebdatasetsdecantingweb} experiments. All models are evaluated on the same eight downstream benchmarks. Compared with the educational content selected for FineWeb-Edu, Dolma covers a broader mixture of sources, providing an additional setting for examining the effectiveness of our method under a different pretraining distribution.

Table~\ref{tb:downstream} shows that our method achieves the highest average accuracy of 45.9, outperforming DeepSeekMoE, the strongest baseline on average, by 2.9 percentage points and GShard by 4.1 points. Our method ranks first on six of the eight benchmarks and improves over GShard on all eight. The improvements span commonsense reasoning, natural language inference, and sentiment classification, with gains of 6.5 points on ARC-E, 7.8 points on PIQA, 4.3 points on HellaSwag, and 6.6 points on SST-2 relative to GShard. These results extend the performance advantage observed in the main experiments to a different pretraining corpus.

Dolma also provides a more challenging pretraining setting for these downstream benchmarks under our training budget. Compared with the corresponding FineWeb-Edu results in Table~\ref{tb:downstream_main}, the average accuracy of every baseline evaluated on both corpora decreases. For example, GShard drops from 45.1 to 41.8, while DeepSeekMoE drops from 45.3 to 43.0. In this setting, the average improvement of our method over GShard increases from 2.6 points on FineWeb-Edu to 4.1 points on Dolma. The advantage over the strongest baseline also widens, from 2.4 to 2.9 points. The larger gains are particularly evident on ARC-E, PIQA, and HellaSwag, where the improvements over GShard increase from 3.0, 2.2, and 1.2 points to 6.5, 7.8, and 4.3 points, respectively.

Our method also exhibits the smallest decrease in average accuracy among the methods evaluated on both corpora: 1.8 points, compared with decreases ranging from 2.3 to 3.8 points for the baselines. Thus, the advantage persists as the pretraining corpus changes and becomes more pronounced in a setting where the baselines achieve lower downstream accuracy. Together, these results support the effectiveness of our method across pretraining corpora and show that its benefits remain substantial under the more challenging Dolma setting.

\subsection{Performance at Larger Model Scales}
\label{app:upstream_6b}

We complement the upstream evaluation at the 1.8B scale reported
in the main text with results for the 6.6B, 32-expert configuration.
Table~\ref{tb:pretraining_large_scale} reports language modeling
performance and estimated training costs, allowing us to examine
whether the advantages observed at the smaller scale persist
at the larger scale.

As shown in Table~\ref{tb:pretraining_large_scale}, \texttt{StaVER} achieves
the lowest training perplexity, test perplexity, and NLL loss among
all compared methods. Relative to GShard, the strongest baseline
in language modeling performance, \texttt{StaVER} reduces training perplexity
from 18.74 to 17.60 and test perplexity from 18.97 to 17.89.
The relative reduction in test perplexity increases from 3.0\%
at the 1.8B scale to 5.7\% at the 6.6B scale.
This larger improvement shows that \texttt{StaVER} retains its performance
advantage as model size and the number of experts increase,
providing evidence of its scalability within the evaluated range.

The estimated training costs also preserve the favorable
performance--computation trade-off observed in the main experiments.
Using the relative FLOPs from the 1.8B setting to estimate costs
at the larger scale, \texttt{StaVER} requires approximately 18.5\% fewer
training FLOPs than GShard and DeepSeekMoE.
Switch Transformer and StableMoE have lower estimated costs with
their Top-1 routing designs, while \texttt{StaVER} achieves lower test
perplexity by 1.99 and 2.52 points, respectively.
Together, these results show that \texttt{StaVER} remains effective at
the 6.6B scale, combining stronger language modeling performance
with a favorable estimated training cost relative to the
conventional Top-$k$ baselines.

\begin{table*}[t]
\centering
\small
\setlength{\tabcolsep}{5pt}
\renewcommand{\arraystretch}{1.18}
\definecolor{LargeScaleOurs}{HTML}{EAF2FB}

\caption{\textbf{Large-scale pretraining results on FineWeb-Edu.}
We report total and activated parameter counts, estimated training
FLOPs, and language modeling performance for 6.6B MoE models with
32 experts. Bold values denote the lowest perplexity and NLL loss.}
\label{tb:pretraining_large_scale}

\begin{adjustbox}{max width=\textwidth}
\begin{tabular}{@{}lcccccc@{}}
\toprule
\raisebox{-2.0ex}[0pt][0pt]{Method}
& \multicolumn{2}{c}{Parameters (B)}
& \multicolumn{1}{c}{Training cost}
& \multicolumn{3}{c}{Language modeling} \\
\cmidrule(lr){2-3}
\cmidrule(lr){4-4}
\cmidrule(l){5-7}
& Total & Active
& FLOPs $\downarrow$
& Train PPL $\downarrow$
& Test PPL $\downarrow$
& NLL Loss $\downarrow$ \\
\midrule

GShard
& 6.6 & 1.70 & $1.09\times10^{21}$
& 18.74 & 18.97 & 2.94 \\

Switch Transformer
& 6.6 & 1.09 & $7.54\times10^{20}$
& 19.71 & 19.88 & 2.98 \\

StableMoE
& 6.6 & 1.09 & $7.54\times10^{20}$
& 20.86 & 20.41 & 3.02 \\

DeepSeekMoE
& 6.6 & 1.70 & $1.09\times10^{21}$
& 19.32 & 19.54 & 2.97 \\

Auxilary-FreeMoE
& 6.6 & 1.70 & $1.09\times10^{21}$
& 20.74
& 20.45
& 3.04\\

\rowcolor{LargeScaleOurs}
\textbf{Ours}
& 6.6 & 1.34 & $8.88\times10^{20}$
& \textbf{17.60} & \textbf{17.89} & \textbf{2.87} \\

\bottomrule
\end{tabular}
\end{adjustbox}

\end{table*}

\subsection{Training Efficiency of Sampling-Based Routing}
\label{app:expert_activation}

\begin{figure}[t]
    \centering
    \includegraphics[width=\linewidth]{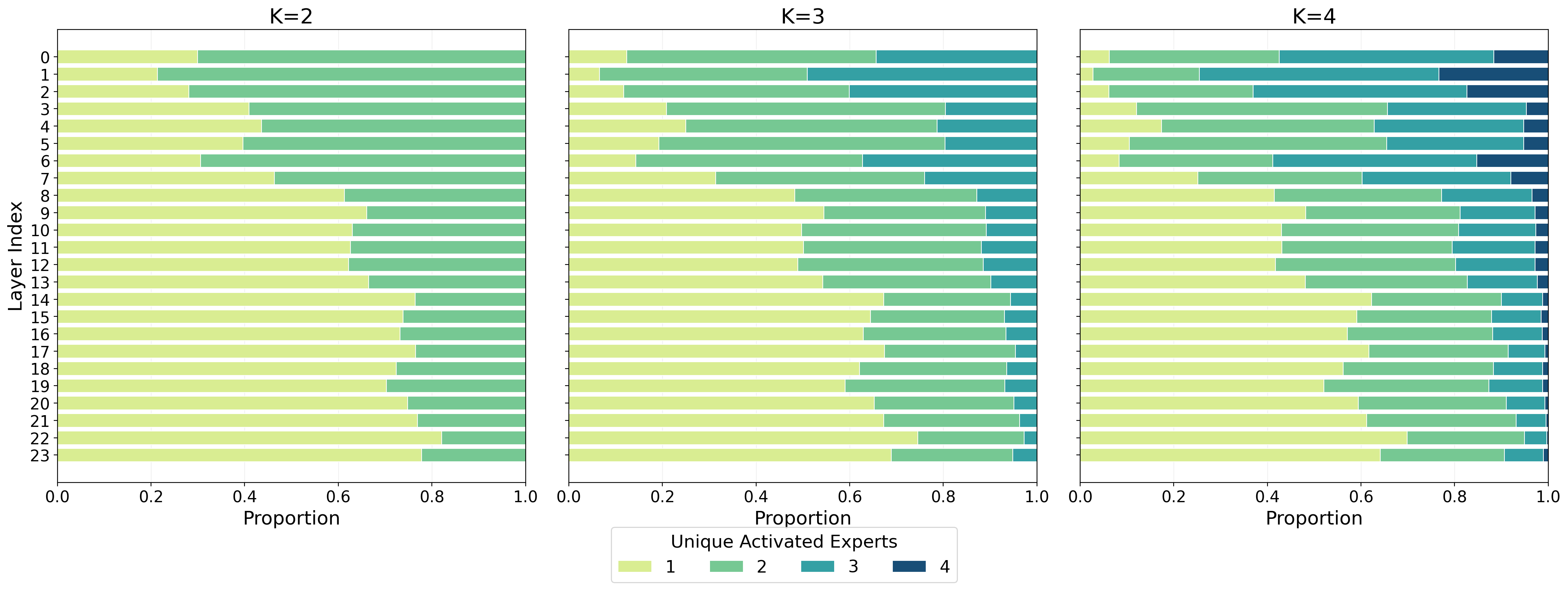}
    \caption{\textbf{Layer-wise expert activation under stochastic routing.}
The bars show the proportion of tokens activating different numbers of unique experts in each layer for $K \in \{2,3,4\}$ samples. Increasing $K$ activates more distinct experts, although repeated samples frequently select the same expert.}
    \label{fig:unique_expert}
\end{figure}

Our proposed sampling-based routing improves training efficiency by
activating fewer distinct experts per token. Unlike conventional
Top-$K$ routing, which selects $K$ distinct experts, repeated
samples in \texttt{StaVER} can select the same expert. These selections
can share a single expert evaluation, reducing expert computation.
Figures~\ref{fig:unique_expert} illustrate this behavior across
layers and its relationship with downstream performance for
$K \in \{2,3,4\}$.

\textbf{Fewer activated experts across layers.}
Figure~\ref{fig:unique_expert} shows that \texttt{StaVER} frequently
activates fewer than $K$ distinct experts, with the activation
distribution varying across tokens and layers.
Earlier layers generally have a larger proportion of tokens
activating multiple experts, whereas single-expert activation
becomes more prevalent in deeper layers.
This pattern persists as $K$ increases: additional samples
activate more distinct experts, but repeated selections remain
common. Consequently, a larger sampling budget does not require
a proportional increase in expert computation.

The average numbers of unique activated experts are 1.41, 1.69,
and 1.91 for $K=2$, $3$, and $4$, respectively.
Compared with activating $K$ distinct experts per token, these
values represent reductions of approximately 29.5\%, 43.7\%,
and 52.3\% in unique expert activations.
When repeated selections reuse the same expert output, these
reductions directly lower the computation performed by the
expert networks.
In particular, increasing the sampling budget from two to four
raises the average number of activated experts from 1.41 to
only 1.91. \texttt{StaVER} therefore supports additional routing samples
while keeping the number of distinct expert evaluations small.
\begin{table}[t]
\vspace{-10pt}
    \centering
    \caption{\textbf{Ablation on Load Balancing coefficient $\alpha$.} This table reports perplexity under different $\alpha$ values. \texttt{StaVER} performs best at $\alpha =0.1$ and remains stable over a broad range.}
    \vspace{-0.1in}
    \label{tb:ablation_alpha}
    \resizebox{0.5\textwidth}{!}{%
    \begin{tabular}{cccccccc}
    \toprule
       $\alpha$  &0 &0.001 &0.01 & 0.1& 0.2 & 1 & 10\\
    \midrule
       PPL$\downarrow$  & 96.95& 45.88& 25.91& 25.74 &25.74&25.85&27.42\\
    \bottomrule
    \end{tabular}
    }
\vspace{-0.1in}
\end{table}

\subsection{Hyperparameter Sensitivity}
\label{app:hyperparameter_sensitivity}

We evaluate the sensitivity of StaVER to two hyperparameters:
the load-balancing coefficient $\alpha$ and the Gumbel-Softmax
temperature $\tau$. The coefficient $\alpha$ controls the strength
of the prior matching term on the aggregated routing distribution,
while $\tau$ controls the smoothness of the continuous relaxation
used for gradient estimation in straight-through Gumbel-Softmax.
Tables~\ref{tb:ablation_alpha}
and~\ref{tb:ablation_temp} report perplexity under
different coefficient values and temperature settings.
\begin{table}[b]
    \centering
    \caption{\textbf{Ablation on Gumbel Temperature $\tau$.} In this table, we compares annealed and fixed temperature settings for Gumbel-Softmax routing. Annealing $\tau$ consistently achieves lower perplexity than fixed temperatures.}
    \label{tb:ablation_temp}
    \resizebox{0.75\textwidth}{!}{%
    \begin{tabular}{ccccccccc}
    \toprule
    \multirow{2}{*}{$\tau$ Setting}
    & \multicolumn{4}{c}{Anneal To}
    & \multicolumn{4}{c}{Fixed} \\
    \cmidrule(lr){2-5} \cmidrule(lr){6-9}
        & 0.7 & 0.5 & 0.3 & 0.1
        & 1.0 & 0.5 & 0.3 & 0.1 \\
    \midrule
    PPL$\downarrow$ & 26.23 &25.98 &25.97 &25.74 &28.09 &27.17 &26.55 &26.28 \\
    \bottomrule
    \end{tabular}
    }
    \vspace{-0.1in}
\end{table}
\textbf{\texttt{StaVER} performs well across a broad range of $\alpha$.}
Table~\ref{tb:ablation_alpha} shows that removing the
load-balancing regularizer ($\alpha=0$) results in a high
perplexity of 96.95. Introducing a small coefficient of
$\alpha=0.001$ reduces perplexity to 45.88, and increasing it
to $0.01$ further improves perplexity to 25.91.
Performance remains close to the best result for
$\alpha \in \{0.01,0.1,1\}$, with perplexities of 25.91,
25.74, and 25.85, respectively.
These settings span two orders of magnitude, yet differ by
at most 0.17 perplexity.
Increasing $\alpha$ to 10 raises perplexity to 27.42,
suggesting that excessively strong regularization can compromise
language modeling performance.
Overall, these results support the importance of the
load-balancing regularizer while showing that StaVER does not
require a narrowly tuned coefficient within the effective range.
The best observed result is obtained with $\alpha=0.1$.

\textbf{Temperature annealing consistently improves perplexity.} Table~\ref{tb:ablation_temp} compares annealed and
fixed Gumbel-Softmax temperatures.
For each temperature evaluated under both settings,
$\tau \in \{0.5,0.3,0.1\}$, annealing achieves lower perplexity
than using that temperature throughout training.
Specifically, annealing reduces perplexity from 27.17 to 25.98
at $\tau=0.5$, from 26.55 to 25.97 at $\tau=0.3$, and from
26.28 to 25.74 at $\tau=0.1$.
Among the evaluated annealing settings, lowering the final
temperature from 0.7 to 0.1 improves perplexity from 26.23
to 25.74.

These results favor gradually sharpening the continuous
relaxation during training.
A higher temperature produces softer relaxed samples,
whereas a lower temperature brings them closer to the
discrete selections used in the forward pass.
Annealing allows this relaxation to change over training,
and its advantage over matched fixed temperatures indicates
that the temperature schedule matters beyond the final
temperature alone.
Within the evaluated settings, annealing to $\tau=0.1$
achieves the lowest perplexity.

\subsection{Token-level routing distribution and agreements.}
To examine the sampled distribution over experts for individual tokens, we select three representative tokens with low, median, and high routing entropy and perform 32 independent inference runs using different random seeds while keeping the model parameters and inputs fixed. The top row compares the router posterior with the expert sample probability, while the bottom row shows which experts are sampled across 32 inference runs. Across all three tokens, the empirical frequencies closely match the router posterior. For the low-entropy token, the posterior is concentrated on expert 3, yielding identical expert selections across runs and a total variance of 0. For the median-entropy token, sampling primarily selects expert 8, with occasional selections of other experts, resulting in a total variance of 0.1457. For the high-entropy token, probability mass is distributed across multiple experts, producing more varied selections and a higher total variance of 0.3906. These examples illustrate that, while sample probability of low-entropy tokens are highly concentrated, the expert support size grows as entropy increases. 
\begin{figure}[h!]
    \centering
    \includegraphics[width=\linewidth]{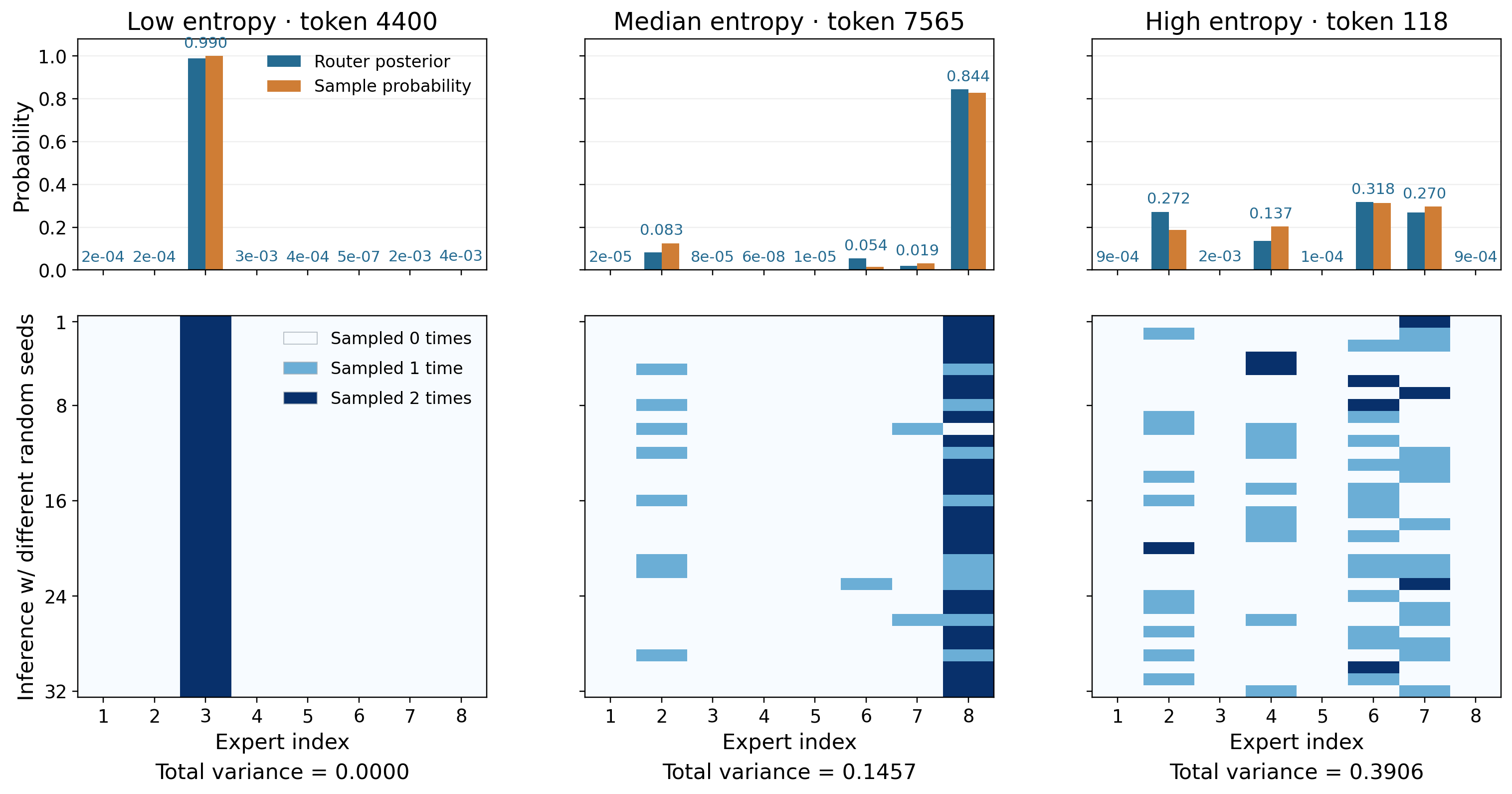}
    \caption{\textbf{Top:} Router posterior and empirical expert sample probability for tokens with 3 different routing entropy. Expert sample probability closely follows the routing posterior across all three entropy levels. \textbf{Bottom:} Sampled experts with 32 independent inference for 3 tokens. Sampling variance increases with routing entropy and remains small.}
    \label{fig:token_level_sampling}
\end{figure}

\subsection{Train-Inference Consistency}
\begin{figure}[t]
    \centering
    \begin{subfigure}[b]{0.48\textwidth}
        \centering
        \includegraphics[width=\textwidth]{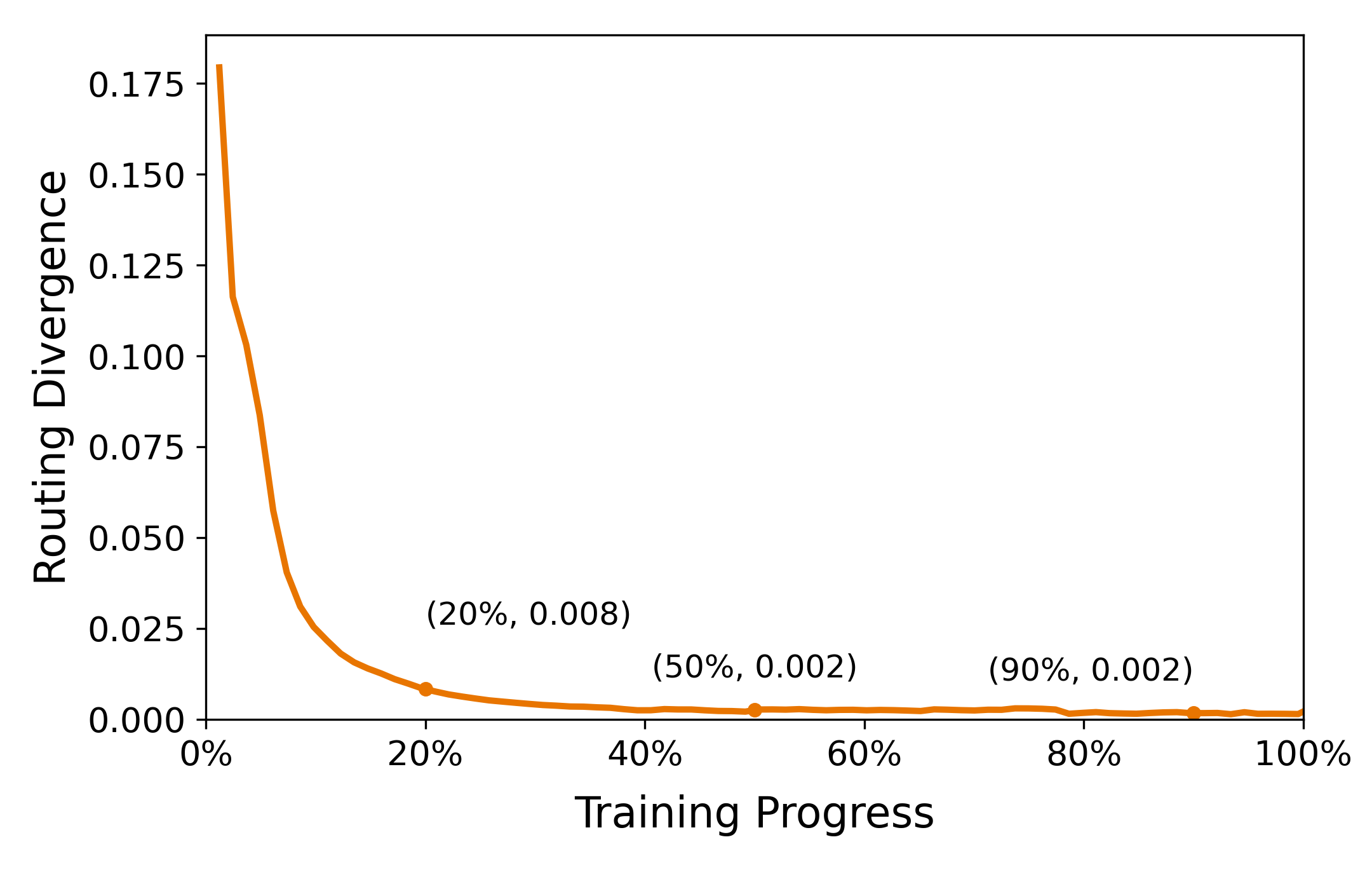}

        \caption{Routing divergence between router posterior during training and during inference.}
        \label{fig:routing_divergence}
    \end{subfigure}
    \hfill
    \begin{subfigure}[b]{0.48\textwidth}
        \centering
        \includegraphics[width=\textwidth]{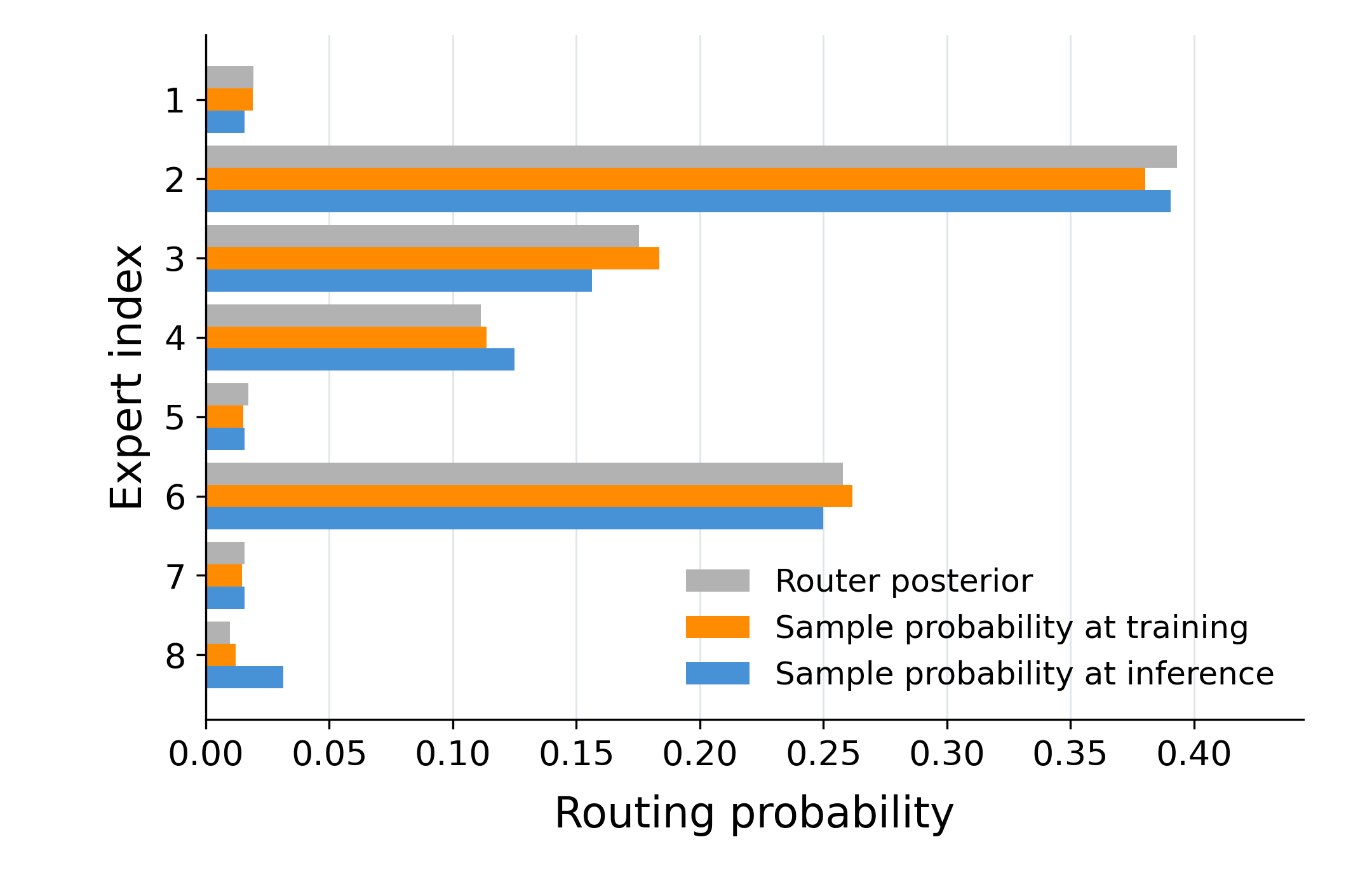}
        \caption{Comparison of router posterior and expert sample probability during training in the last epoch and during inference. }
        \label{fig:token_routing_probabilities}
    \end{subfigure}
    \caption{Train-Inference Consistency. \textbf{(a)} Router posterior stabilize early in training and approach the final inference distribution. \textbf{(b)} Both empirical sampling distributions closely follows the router posterior.}
\end{figure}

To investigate the routing consistency between training and inference, in Fig.~\ref{fig:routing_divergence} we track the averaged KL divergence for a batch of tokens between the training-time and inference-time routing distributions throughout pretraining. The divergence decreases rapidly and stabilizes at about 0.002 after 50\% of training. Thus, the posterior converges early in pretraining, and thereafter the posterior used at inference closely resembles the one used during training. As shown in Fig.~\ref{fig:token_routing_probabilities}, for a fixed input token, we compare the router posterior with its empirical routing probabilities over the final training epoch and over repeated inference passes. As both are drawn from the converged posterior, the two empirical distributions closely align with it, confirming that the sampled expert sets at training and inference are statistically consistent. 
\subsection{Routing Stability under Stochastic Sampling}
\begin{figure}[b]
        \centering
        \includegraphics[width=0.8\linewidth]{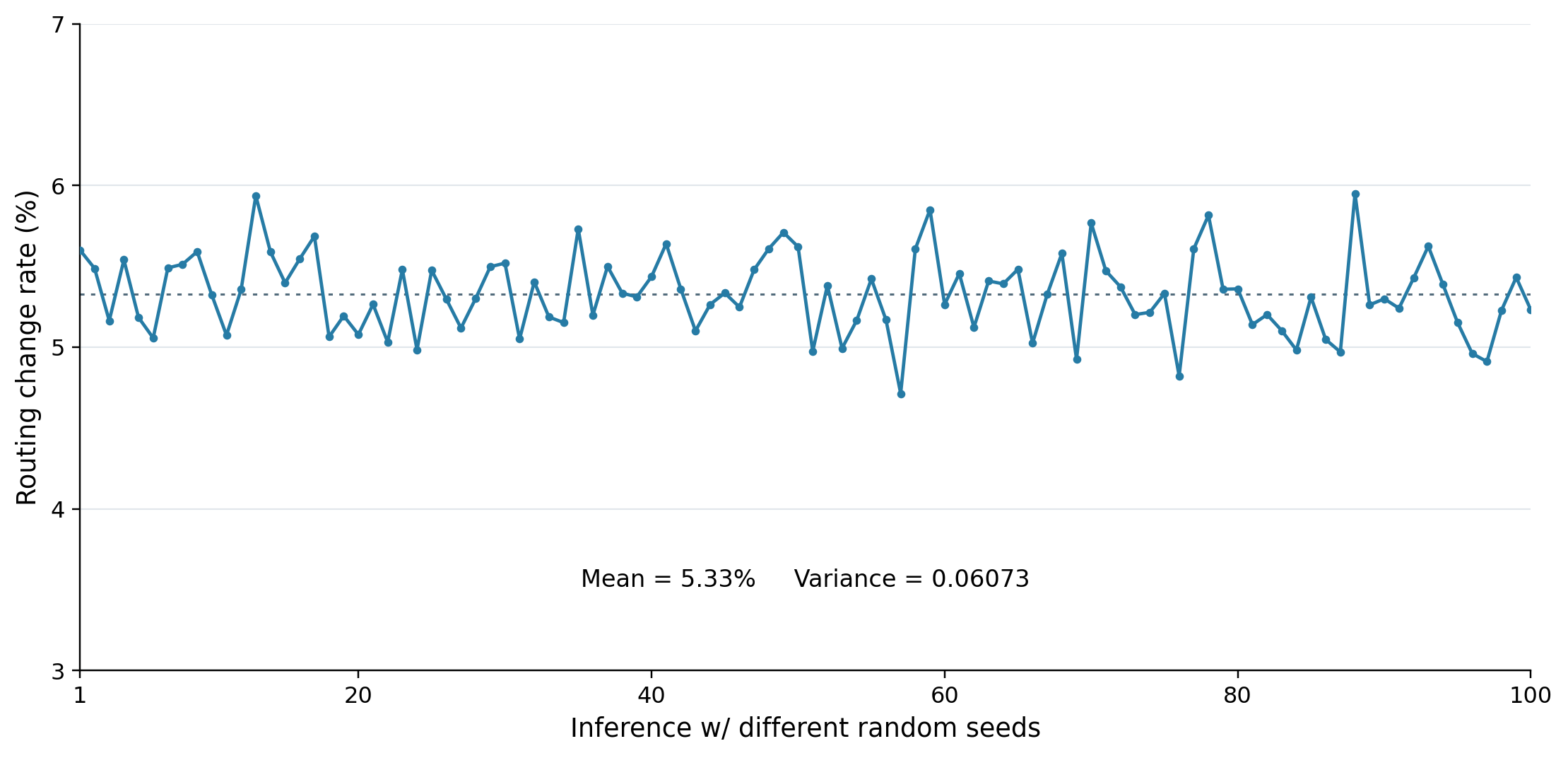}
        \caption{Routing change rate of inference across 100 random seeds. Sampling-induced routing change remain low at 5.33\%, with a small variance of 0.06\%}
        \label{fig:sample_routing_change}
    \end{figure}

To quantify the routing variability introduced by stochastic sampling, we run inference on 10K tokens for 100 random seeds and measure the token routing change rate compared with the first inference. As shown in Figure~\ref{fig:sample_routing_change}, the change rate remains concentrated around a mean of 5.33\%, with little variation across seeds. This indicates that the magnitude of sampling-induced routing variability is consistently small across repeated inference runs.

We add this mean as a reference line in Figure~\ref{fig:sample_routing_change}. The sampling-induced change rate is lower than the perturbation-induced rates across all evaluated conditions, showing that sampling introduces relatively limited variability compared with the perturbations considered in our experiments.

\begin{figure}[h!]
    \centering
    \includegraphics[width=0.8\linewidth]{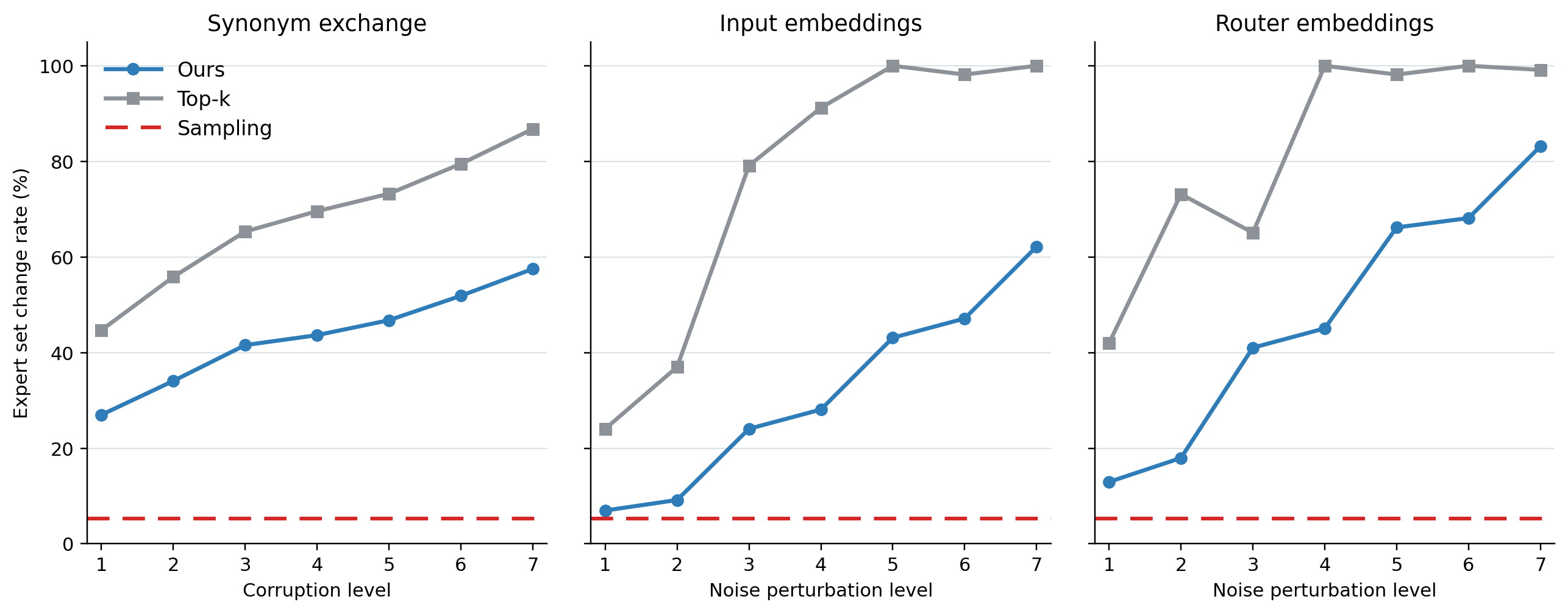}
    \caption{Comparison of routing change induced by sampling and perturbation. Sampling method changes only 5.33\% of the expert set on average, which is much smaller than the perturbation-induced change rate which reaches up to 80\%.}
    \label{fig:change_rate_with_sample}
\end{figure}
\subsection{Effect of sampling number and Inference Variance}
\textbf{Effect of sampling number $K$.} In Table~\ref{tb:inference_variance} we evaluate additional values of expert sampling number \(K\) to examine its effect on downstream performance. Increasing \(K\) improves average accuracy from 47.7\% to 48.0\% with 8 experts, from 50.3\% to 50.7\% with 16 experts, and from 53.1\% to 53.4\% with 32 experts. However, even the smallest evaluated \(K\) at each scale already outperforms all baseline routing methods in average accuracy. This suggests that our method achieves strong performance with a small \(K\), while increasing \(K\) provides further improvements.

\textbf{Inference variance across multiple random seeds.} We repeat inference in Table~\ref{tb:inference_variance} with different random seeds and report the mean and standard deviation of accuracy. Across the evaluated configurations, the standard deviation of average accuracy ranges from 0.07 to 0.17 percentage points, indicating limited sensitivity to the inference seed. Increasing \(K\) also reduces inference variability, lowering standard deviation by up to 0.08 percentage points. Thus, larger \(K\) improves both average performance and its consistency across inference runs, but at the cost of more computation resources.

\subsection{Load balancing for all 24 layers}
\begin{figure}[b]
\vspace{-25pt}
    \centering
    \includegraphics[width=\linewidth]{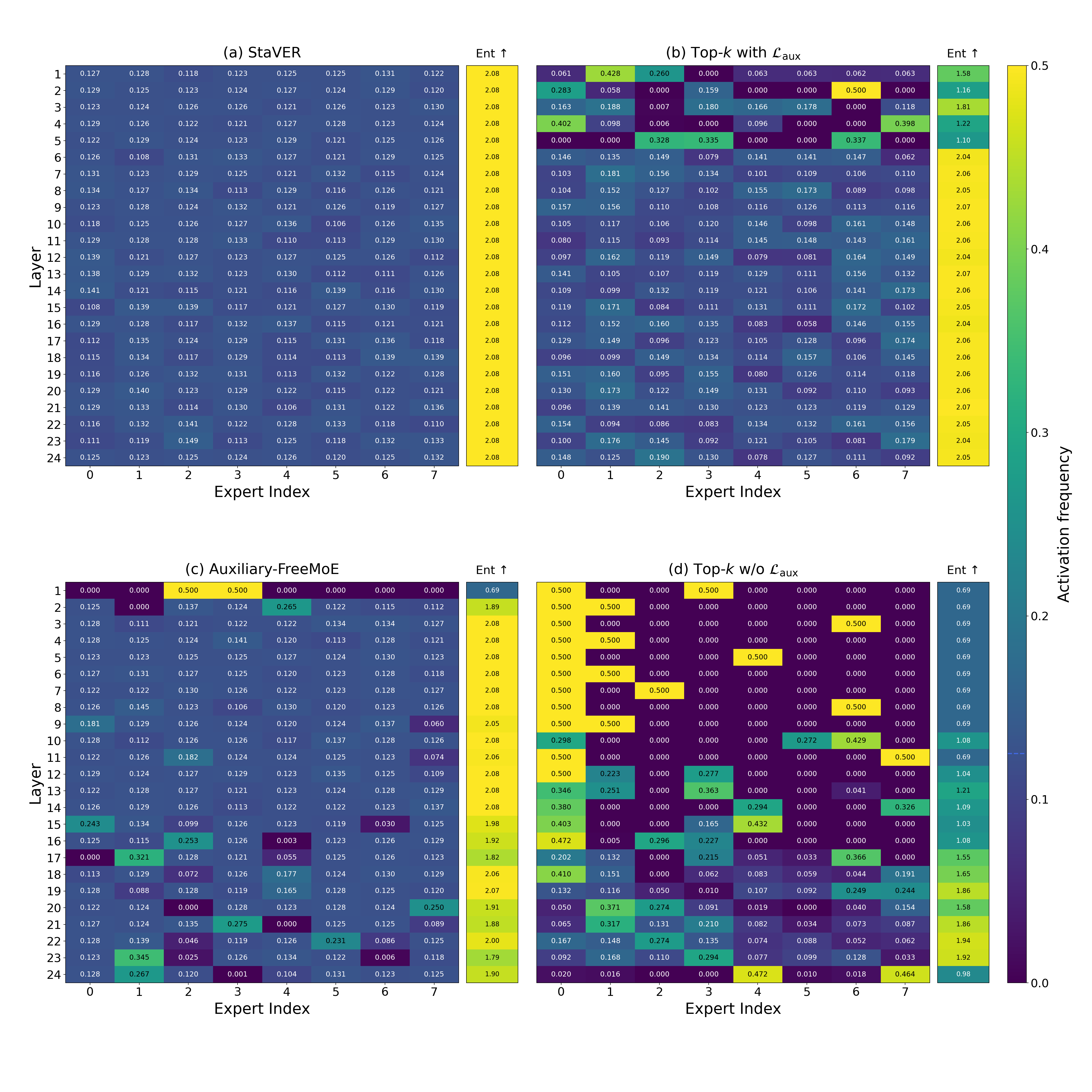}
    \vspace{-30pt}
    \caption{\textbf{Statistical analysis of expert load for all 24 layers.} Each row reports normalized expert activation frequencies within a layer. The adjacent column gives the corresponding load entropy (Ent $\uparrow$), with higher values indicating more balanced expert utilization. \texttt{StaVER} maintains near-uniform expert usage across all layers.}
    \label{fig:load_balancing_all}
\end{figure}

 Figure~\ref{fig:load_balancing_all} compares expert load distributions of all 24 layers. Compared with the result for the last 12 layers, Top-$k$ with $\mathcal{L}_{\mathrm{aux}}$ and Auxiliary-FreeMoE struggles to balance load in the first 4 layers, with activation concentrating on a few experts. In contrast, our method maintain high entropy across all layers. Expert activation
shares remain close to 1/8, indicating balanced utilization of all eight experts at every depth.

\begingroup
\providecolor{headerblue}{RGB}{220,232,246}
\providecolor{stripeblue}{RGB}{241,246,252}
\newcommand{\synentry}[2]{\ensuremath{#1\,{\scriptstyle\pm #2}}}
\begin{table}[h]
\centering
\small
\setlength{\tabcolsep}{2.5pt}
\renewcommand{\arraystretch}{1.18}
\caption{Effect of \(K\) and inference variation on downstream performance. We report accuracy (\%) on eight downstream benchmarks across three model scales. Results for our method are reported under different values of \(K\) with mean $\pm$ standard deviation across 3 inference runs with different random seeds. Avg. denotes the average accuracy across tasks. Bold and underlined values indicate the best and second-best results within each model scale, respectively.}
\label{tb:inference_variance}
\vspace{-7pt}
\begin{adjustbox}{max width=\textwidth}
\begin{tabular}{l|l|cccccccc|c}
\toprule
\rowcolor{headerblue}
\textbf{Setting} & \textbf{Method} & \textbf{ARC-E} & \textbf{PIQA} & \textbf{SIQA} & \textbf{WINO} & \textbf{HELLA} & \textbf{MNLI} & \textbf{QNLI} & \textbf{SST-2} & \textbf{Avg.} \\
\midrule
\cellcolor{white}
& GShard
& \ensuremath{41.4}
& \ensuremath{59.1}
& \ensuremath{39.0}
& \ensuremath{50.1}
& \ensuremath{32.0}
& \ensuremath{34.0}
& \ensuremath{49.7}
& \ensuremath{55.3}
& \ensuremath{45.1} \\
\rowcolor{stripeblue}
\cellcolor{white}
& Switch Transformer
& \ensuremath{38.8}
& \ensuremath{60.6}
& \ensuremath{38.0}
& \ensuremath{50.7}
& \ensuremath{32.2}
& \ensuremath{34.6}
& \ensuremath{47.5}
& \ensuremath{59.3}
& \ensuremath{45.2} \\
\cellcolor{white}
& StableMoE
& \ensuremath{41.6}
& \ensuremath{59.6}
& \ensuremath{38.7}
& \ensuremath{50.6}
& \ensuremath{32.7}
& \ensuremath{34.9}
& \ensuremath{51.5}
& \ensuremath{51.0}
& \ensuremath{45.1} \\
\rowcolor{stripeblue}
\cellcolor{white}
& Auxiliary-FreeMoE
& \ensuremath{41.5}
& \ensuremath{59.7}
& \ensuremath{38.8}
& \ensuremath{50.5}
& \ensuremath{32.6}
& \ensuremath{34.8}
& \ensuremath{51.3}
& \ensuremath{52.0}
& \ensuremath{45.2} \\
\cellcolor{white}
& DeepSeekMoE
& \ensuremath{40.9}
& \ensuremath{59.5}
& \ensuremath{39.0}
& \ensuremath{49.0}
& \ensuremath{32.6}
& \ensuremath{33.1}
& \ensuremath{47.4}
& \ensuremath{60.9}
& \ensuremath{45.3} \\
\rowcolor{stripeblue}
\cellcolor{white}
& Ours (deterministic)
& \ensuremath{44.0}
& \ensuremath{\underline{61.4}}
& \ensuremath{39.0}
& \ensuremath{51.3}
& \ensuremath{33.1}
& \ensuremath{35.4}
& \ensuremath{\underline{52.5}}
& \ensuremath{63.4}
& \ensuremath{47.5} \\
\cellcolor{white}
& Ours ($K=2$)
& \synentry{44.4}{0.25}
& \synentry{61.3}{0.17}
& \synentry{\underline{39.2}}{0.18}
& \synentry{51.2}{0.16}
& \synentry{33.2}{0.21}
& \synentry{35.7}{0.22}
& \synentry{52.4}{0.17}
& \synentry{64.0}{0.19}
& \synentry{47.7}{0.16} \\
\rowcolor{stripeblue}
\cellcolor{white}
& Ours ($K=4$)
& \synentry{\underline{44.7}}{0.19}
& \synentry{\mathbf{61.5}}{0.13}
& \synentry{39.1}{0.14}
& \synentry{\underline{51.4}}{0.12}
& \synentry{\mathbf{33.4}}{0.16}
& \synentry{\underline{36.0}}{0.17}
& \synentry{52.3}{0.13}
& \synentry{\underline{64.5}}{0.14}
& \synentry{\underline{47.9}}{0.12} \\
\cellcolor{white}\multirow{-9}{*}{\makecell[l]{\textbf{8 Experts}\\\textit{1.8B params}}}
& Ours ($K=8$)
& \synentry{\mathbf{44.9}}{0.14}
& \synentry{\underline{61.4}}{0.09}
& \synentry{\mathbf{39.3}}{0.10}
& \synentry{\mathbf{51.6}}{0.09}
& \synentry{\underline{33.3}}{0.12}
& \synentry{\mathbf{36.1}}{0.12}
& \synentry{\mathbf{52.6}}{0.09}
& \synentry{\mathbf{64.7}}{0.10}
& \synentry{\mathbf{48.0}}{0.09} \\
\midrule
\cellcolor{white}
& GShard
& \ensuremath{43.0}
& \ensuremath{60.5}
& \ensuremath{38.8}
& \ensuremath{50.2}
& \ensuremath{32.9}
& \ensuremath{35.5}
& \ensuremath{52.5}
& \ensuremath{64.8}
& \ensuremath{47.3} \\
\rowcolor{stripeblue}
\cellcolor{white}
& Switch Transformer
& \ensuremath{41.5}
& \ensuremath{60.7}
& \ensuremath{39.4}
& \ensuremath{50.4}
& \ensuremath{32.1}
& \ensuremath{36.5}
& \ensuremath{52.9}
& \ensuremath{64.0}
& \ensuremath{47.2} \\
\cellcolor{white}
& StableMoE
& \ensuremath{42.9}
& \ensuremath{60.8}
& \ensuremath{38.9}
& \ensuremath{50.3}
& \ensuremath{33.0}
& \ensuremath{35.8}
& \ensuremath{52.8}
& \ensuremath{61.7}
& \ensuremath{47.0} \\
\rowcolor{stripeblue}
\cellcolor{white}
& Auxiliary-FreeMoE
& \ensuremath{42.8}
& \ensuremath{60.9}
& \ensuremath{39.0}
& \ensuremath{50.2}
& \ensuremath{33.1}
& \ensuremath{35.9}
& \ensuremath{52.7}
& \ensuremath{62.0}
& \ensuremath{47.1} \\
\cellcolor{white}
& DeepSeekMoE
& \ensuremath{43.2}
& \ensuremath{61.4}
& \ensuremath{39.2}
& \ensuremath{50.5}
& \ensuremath{33.3}
& \ensuremath{36.2}
& \ensuremath{53.3}
& \ensuremath{64.2}
& \ensuremath{47.7} \\
\rowcolor{stripeblue}
\cellcolor{white}
& Ours (deterministic)
& \ensuremath{46.9}
& \ensuremath{63.7}
& \ensuremath{\underline{40.8}}
& \ensuremath{52.6}
& \ensuremath{35.7}
& \ensuremath{37.9}
& \ensuremath{55.3}
& \ensuremath{68.1}
& \ensuremath{50.1} \\
\cellcolor{white}
& Ours ($K=4$)
& \synentry{47.2}{0.22}
& \synentry{\underline{63.9}}{0.18}
& \synentry{40.7}{0.20}
& \synentry{52.8}{0.21}
& \synentry{35.6}{0.24}
& \synentry{\underline{38.3}}{0.21}
& \synentry{55.4}{0.18}
& \synentry{68.6}{0.20}
& \synentry{50.3}{0.17} \\
\rowcolor{stripeblue}
\cellcolor{white}
& Ours ($K=8$)
& \synentry{\underline{47.5}}{0.17}
& \synentry{63.6}{0.14}
& \synentry{\mathbf{40.9}}{0.15}
& \synentry{\underline{52.9}}{0.16}
& \synentry{\mathbf{35.9}}{0.18}
& \synentry{38.1}{0.16}
& \synentry{\underline{55.7}}{0.14}
& \synentry{\underline{69.0}}{0.15}
& \synentry{\underline{50.4}}{0.13} \\
\cellcolor{white}\multirow{-9}{*}{\makecell[l]{\textbf{16 Experts}\\\textit{3.4B params}}}
& Ours ($K=12$)
& \synentry{\mathbf{47.8}}{0.12}
& \synentry{\mathbf{64.1}}{0.10}
& \synentry{\underline{40.8}}{0.11}
& \synentry{\mathbf{53.2}}{0.12}
& \synentry{\underline{35.8}}{0.13}
& \synentry{\mathbf{38.6}}{0.12}
& \synentry{\mathbf{55.9}}{0.10}
& \synentry{\mathbf{69.3}}{0.11}
& \synentry{\mathbf{50.7}}{0.09} \\
\midrule
\cellcolor{white}
& GShard
& \ensuremath{47.2}
& \ensuremath{64.5}
& \ensuremath{41.7}
& \ensuremath{53.2}
& \ensuremath{36.9}
& \ensuremath{38.9}
& \ensuremath{56.2}
& \ensuremath{70.8}
& \ensuremath{51.2} \\
\rowcolor{stripeblue}
\cellcolor{white}
& Switch Transformer
& \ensuremath{46.1}
& \ensuremath{64.8}
& \ensuremath{41.1}
& \ensuremath{53.6}
& \ensuremath{36.6}
& \ensuremath{39.2}
& \ensuremath{55.8}
& \ensuremath{70.2}
& \ensuremath{50.9} \\
\cellcolor{white}
& StableMoE
& \ensuremath{45.6}
& \ensuremath{63.5}
& \ensuremath{40.8}
& \ensuremath{52.9}
& \ensuremath{36.1}
& \ensuremath{38.5}
& \ensuremath{56.0}
& \ensuremath{66.7}
& \ensuremath{50.0} \\
\rowcolor{stripeblue}
\cellcolor{white}
& Auxiliary-FreeMoE
& \ensuremath{45.8}
& \ensuremath{63.7}
& \ensuremath{40.9}
& \ensuremath{52.8}
& \ensuremath{36.2}
& \ensuremath{38.6}
& \ensuremath{56.1}
& \ensuremath{67.0}
& \ensuremath{50.1} \\
\cellcolor{white}
& DeepSeekMoE
& \ensuremath{46.8}
& \ensuremath{64.2}
& \ensuremath{41.5}
& \ensuremath{53.0}
& \ensuremath{36.4}
& \ensuremath{38.8}
& \ensuremath{56.5}
& \ensuremath{68.6}
& \ensuremath{50.7} \\
\rowcolor{stripeblue}
\cellcolor{white}
& Ours (deterministic)
& \ensuremath{49.7}
& \ensuremath{\underline{66.8}}
& \ensuremath{42.2}
& \ensuremath{54.3}
& \ensuremath{\underline{38.2}}
& \ensuremath{40.7}
& \ensuremath{58.4}
& \ensuremath{72.9}
& \ensuremath{52.9} \\
\cellcolor{white}
& Ours ($K=8$)
& \synentry{50.1}{0.25}
& \synentry{66.7}{0.24}
& \synentry{\underline{42.3}}{0.25}
& \synentry{54.5}{0.24}
& \synentry{38.1}{0.18}
& \synentry{41.0}{0.21}
& \synentry{\underline{58.6}}{0.19}
& \synentry{73.4}{0.23}
& \synentry{53.1}{0.14} \\
\rowcolor{stripeblue}
\cellcolor{white}
& Ours ($K=12$)
& \synentry{\underline{50.4}}{0.19}
& \synentry{\mathbf{66.9}}{0.18}
& \synentry{42.2}{0.19}
& \synentry{\underline{54.7}}{0.18}
& \synentry{\mathbf{38.3}}{0.14}
& \synentry{\underline{41.3}}{0.16}
& \synentry{58.5}{0.14}
& \synentry{\underline{73.8}}{0.17}
& \synentry{\underline{53.3}}{0.13} \\
\cellcolor{white}\multirow{-9}{*}{\makecell[l]{\textbf{32 Experts}\\\textit{6.6B params}}}
& Ours ($K=16$)
& \synentry{\mathbf{50.6}}{0.14}
& \synentry{\underline{66.8}}{0.13}
& \synentry{\mathbf{42.5}}{0.14}
& \synentry{\mathbf{54.8}}{0.13}
& \synentry{\underline{38.2}}{0.10}
& \synentry{\mathbf{41.5}}{0.12}
& \synentry{\mathbf{58.8}}{0.10}
& \synentry{\mathbf{74.0}}{0.13}
& \synentry{\mathbf{53.4}}{0.10} \\
\bottomrule
\end{tabular}
\end{adjustbox}
\vspace{-5pt}
\end{table}
\endgroup

\end{document}